\documentclass[11pt,a4paper]{article}

\usepackage[utf8]{inputenc}
\usepackage[T1]{fontenc}
\usepackage{lmodern}
\usepackage{microtype}
\usepackage[margin=2.4cm]{geometry}
\usepackage{amsmath,amssymb}
\usepackage{xcolor}
\usepackage{xurl}

\usepackage{placeins}
\usepackage{graphicx}
\usepackage{booktabs}
\usepackage{multirow}
\usepackage{array}
\usepackage{tabularx}
\usepackage{caption}
\usepackage[numbers,sort&compress]{natbib}
\usepackage[colorlinks=true,linkcolor=black,citecolor=black,urlcolor=blue!70!black]{hyperref}

\graphicspath{{figures/}}

\newcolumntype{Y}{>{\raggedright\arraybackslash}X}

\title{\textbf{Physics-Aware World Model and Grouped MPPI Control\\for Product Firing Quality in a Roller Kiln Physics Twin}}
\author{%
  Zhiyi Cheng$^{1}$, Shun Cheng$^{2,*}$\\[0.5em]
  \small $^{1}$School of Intelligent Manufacturing, Guangzhou University of Applied Sciences, Zhaoqing, China\\
  \small $^{2}$School of Computer Science and Software Engineering, Zhaoqing University, Zhaoqing, China\\[0.3em]
  \small $^{*}$Corresponding author: \texttt{zqtigger@gmail.com}
}
\date{December 2026}

\begin{document}
\maketitle

\begin{abstract}
\noindent Industrial roller kilns exhibit strong multi-zone spatio-temporal coupling, large thermal inertia, and unobservable internal product states, rendering conventional zone-wise PID controllers---which track fixed furnace gas temperature setpoints---insufficient for directly optimizing product firing quality. To address this challenge, we design a control framework combining a lightweight physics-aware spatio-temporal world model with grouped Model Predictive Path Integral (MPPI) control, and evaluate it in closed-loop simulation on a 20-zone mechanistic kiln physics twin. The world model (\texttt{PhysicsAwareWorldModel}, 617{,}417 trainable parameters, 4.14\,MB in FP32) incorporates a structured physical transport attention bias, a multi-scale 800\,s prediction horizon, and a three-head bootstrap ensemble whose uncalibrated ensemble dispersion penalizes out-of-distribution (OOD) trajectories. The controller parameterizes multi-zone actions via 28-dimensional grouped temporal splines and optimizes a process-aligned quality cost that downgrades gas temperature tracking to deadband-tolerant constraints while directly steering the slab core temperature---estimated by a deliberately mismatched two-node Eulerian soft sensor---into the target firing window $[1237.94,\, 1267.94]\,\mathrm{K}$, alongside penalties for surface-to-core thermal gradient, preheating zone excursions, and control smoothness. Open-loop and closed-loop experiments demonstrate that: (1)~the world model achieves strictly monotonic 800\,s action responses across all 20 zones (terminal mean temperature rise RMSE $= 5.22\,\mathrm{K}$); (2)~a preheating penalty weight study satisfies its pre-registered dosage criterion, showing that a moderate weight ($w_{\mathrm{pre,max}} = 0.5$) partially recovers core-window occupancy relative to heavy penalization ($w_{\mathrm{pre,max}} = 1.0$) while maintaining all hard constraints; (3)~in a large-sample four-arm benchmark over $n = 10$ fresh independent seeds with common random numbers (CRN), WM-MPPI raises core-window occupancy to $0.787 \pm 0.088$ (inner core-margin band $0.613 \pm 0.096$, zero over-firing), significantly outperforming conventional furnace-gas PID ($0.649$), soft-sensor cascade PID ($0.718$), and multivariable LQ-MPC ($0.695$) by $+13.8$, $+6.9$, and $+9.2$ percentage points, respectively, while reducing the thermal-gradient exceedance integral $\mathrm{gap44}$ to $0.51 \pm 1.07\,\mathrm{K\cdot min}$ (a $98.0\%$--$99.5\%$ reduction that relies in part on the uncalibrated soft sensor's conservative gradient bias), with both core metrics highly significant under two-sided Wilcoxon signed-rank tests with per-metric Holm--Bonferroni correction ($m = 3$, $p_{\mathrm{holm}} = 0.0059$; joint $m = 6$, $p_{\mathrm{holm}} \le 0.0117$), zero furnace-gas violations ($0.00\,\mathrm{min}$), no detected statistically significant energy difference ($p_{\mathrm{holm}} = 0.1934$, point differences $< 0.4\%$), and a shared 8/10 hard-constraint pass rate across all four arms due to exogenous fuel-drift energy-cap exceedances on two extreme seeds; (4)~a soft-sensor gradient bias calibration study yields 0/3 support under strict pre-registered gates, confirming a $+15.4\,\mathrm{K}$ systematic gradient bias and revealing that removing this conservative bias exposes a physical trade-off among core occupancy, thermal gradient, and firing-zone gas limits; and (5)~real-time latency profiling on a 4\,GB consumer GPU (RTX 3050 Ti, FP32, $K = 256$) yields a P99 per-step planning latency of $4.64\,\mathrm{s}$ end-to-end ($2.2\times$ margin) and $5.29$--$5.85\,\mathrm{s}$ under synchronized stage-wise profiling ($1.7\times$--$1.9\times$ margin against the $10\,\mathrm{s}$ control period, $821.1\,\mathrm{MB}$ peak VRAM), with 95.2\% spent in batched world-model inference. All results are obtained in mechanistic-twin simulation and do not constitute a plant-ready industrial controller.

\vspace{0.4em}
\end{abstract}

\FloatBarrier
\section{Introduction}
\label{sec:intro}

Continuous industrial roller hearth kilns are core thermal processing equipment for manufacturing ceramic wall and floor tiles, sanitaryware, and advanced technical ceramics. A typical production kiln exceeds 60\,m in length and is partitioned longitudinally into 15--30 independently heated temperature zones grouped into preheating, firing, and cooling sections. Ceramic slabs are transported continuously by rotating ceramic rollers from the cold inlet to the fired exit, absorbing heat from combustion flue gases and refractory walls via convection and high-temperature thermal radiation while conducting heat internally from the slab surface to its core~\cite{hottel1967radiative}.

Maintaining consistent product firing quality under fuel calorific value fluctuations, ambient heat-loss variations, and throughput changes presents three fundamental control challenges:
\begin{enumerate}
  \item \textbf{Unobservable internal product states:} Industrial kilns instrument each zone with furnace-gas thermocouples, whereas the moving slab core temperature $T_c$ and surface-to-core temperature difference $\Delta T_{\mathrm{gap}} = T_s - T_c$ generally cannot be measured continuously online.
  \item \textbf{Strong spatio-temporal coupling and large thermal inertia:} Thermal response time scales span 10--20\,min, with strong axial coupling mediated by refractory conduction, downstream slab advection, and counter-current flue gas heat exchange.
  \item \textbf{Misalignment between control objectives and process quality:} Conventional multi-zone PID controllers track fixed furnace-gas temperature setpoints, whereas true firing quality depends on keeping the slab core temperature inside a narrow firing window while avoiding preheating thermal shock and excessive surface-to-core thermal gradients.
\end{enumerate}

Recent advances in learned world models~\cite{ha2018world,hafner2025mastering}, physics-informed machine learning~\cite{raissi2019physics}, and parallel sampling-based Model Predictive Path Integral (MPPI) control~\cite{williams2017model,williams2018information} offer a promising paradigm for addressing these difficulties: learning a fast multi-step surrogate dynamics model equipped with ensemble-dispersion risk penalization and directly optimizing multi-zone burner commands under a process-aligned quality objective.

Following this paradigm, we develop a physics-aware spatio-temporal world model and a grouped MPPI controller oriented toward product firing quality, and evaluate the closed-loop system on a 20-zone mechanistic kiln physics twin (\texttt{RollerKilnSimulator}). Our main contributions are: (1)~a formal problem formulation and lumped-parameter mechanistic roller kiln simulator enforcing strict online isolation between ground-truth product states and the control loop; (2)~a lightweight spatio-temporal Transformer world model with structured physical transport attention biases and multi-head continuous-time leaky-kernel ensemble dispersion (used as an uncalibrated OOD risk penalty), coupled with a two-node Eulerian soft sensor and a 28-dimensional grouped MPPI planner with a process-aligned quality cost; and (3)~a comprehensive empirical evaluation covering open-loop forecasting, preheating penalty ablation, a large-sample ($n = 10$) four-arm statistical benchmark against furnace-gas PID, soft-sensor cascade PID, and multivariable LQ-MPC, soft-sensor gradient bias calibration, and single-step real-time latency profiling, accompanied by explicit reporting of result boundaries. Throughout closed-loop simulation, the controller never observes the ground-truth slab core temperature $tc_{\star}$ or thermal gradient $\mathrm{gap}_{\star}$, which are reserved exclusively for offline evaluation (with offline design-stage static bias calibration explicitly disclosed in Section~\ref{sec:soft}). Fig.~\ref{fig:arch} illustrates the 20-zone kiln layout and closed-loop control architecture.

\noindent\textbf{Open-source artifacts and reproducibility:} Core model weights, the mechanistic physics twin, standalone runnable supplementary scripts (including the $n = 10$ four-arm benchmark, statistical testing script, per-step latency profiler, and all transitive runtime modules), all 40 raw trajectory \texttt{.npz} files, and summary logs for Sections~\ref{sec:n10} and~\ref{sec:latency} are publicly available under Apache-2.0 in the tagged snapshot \texttt{v1.0.1-paper-repro}: \url{https://huggingface.co/shun1968/roller-kiln-world-model/tree/v1.0.1-paper-repro} (repository root: \url{https://huggingface.co/shun1968/roller-kiln-world-model}); community operating dataset hub (CC-BY-4.0): \url{https://huggingface.co/datasets/shun1968/roller-kiln-operating-data}; interactive verification and control demo: \url{https://huggingface.co/spaces/shun1968/roller-kiln-world-model-studio}.

\FloatBarrier
\section{Related Work}
\label{sec:related}

\subsection{Thermal Modeling and Predictive Control of Industrial Kilns}
Model Predictive Control (MPC) has decades of successful deployment across multivariable process industries~\cite{qin2003survey}. In high-temperature furnaces and kilns, radiative heat transfer dominates the firing section and is classically modeled via Hottel's zone method~\cite{hottel1967radiative}, coupled with convective heat exchange and transient conduction within moving solids. Extensive mechanistic modeling and optimization studies exist for tunnel and roller kilns: heat recovery optimization and cooling-to-firing air mass-flow allocation have been investigated for energy reduction~\cite{kaya2008model,soussi2017reduction}, alongside broader thermal efficiency analyses~\cite{hussnain2021thermal}; more recent studies address ceramic tunnel kiln modeling, optimization, and control under changing production demands as well as bi-objective roof-tile firing optimization~\cite{arvanitidis2024modeling,arvanitidis2024optimizing}. For roller kilns specifically, hybrid first-principle and data-driven temperature prediction models~\cite{dai2020temperature,chen2021hybrid,luo2022temperature}, parameter-estimation-error-based temperature field optimal control~\cite{chen2022temperature}, and adaptive dynamic programming-based distributed $H_\infty$ control~\cite{luo2025distributed} have been proposed, complemented by parametric combustion-chamber and flue-gas preheating studies~\cite{kummitha2023parametric}. While high-fidelity computational fluid dynamics (CFD) captures three-dimensional reacting flows accurately, its computational cost precludes real-time receding-horizon optimization at a $10\,\mathrm{s}$ control period, motivating lumped-parameter digital twins and learned surrogate models.

\subsection{Soft Sensors for Unobservable Process States}
Because critical product quality variables in process industries are often unmeasurable online or subject to severe measurement lag, soft sensors---combining mechanistic observers or data-driven regressors with available process measurements---are widely employed~\cite{fortuna2007soft,kadlec2009data}. In our closed-loop architecture, the controller relies on a two-node Eulerian thermal soft sensor whose physical parameters are deliberately mismatched from the mechanistic physics twin, while the twin's Lagrangian slab core temperatures remain strictly isolated for offline evaluation.

\subsection{Physics-Informed World Models and Sampling-Based MPC}
Physics-informed neural networks (PINNs) embed conservation laws as soft residuals into training objectives to improve generalization under limited data~\cite{raissi2019physics}. Concurrently, learned world models~\cite{ha2018world,hafner2021dreamerv2,hafner2025mastering} and probabilistic dynamics ensembles such as PETS~\cite{chua2018deep} achieve high sample efficiency by rolling out imagined trajectories under candidate actions, with subsequent extensions to online physical robot learning~\cite{wu2023daydreamer} and scalable implicit world-model planning for continuous control~\cite{hansen2024tdmpc2}; broader perspectives on the interplay between deep learning, reinforcement learning, and world models are surveyed in~\cite{matsuo2022deep}. Deep ensembles with independent initializations and proper scoring rules provide simple, scalable separation of epistemic and aleatoric predictive uncertainty~\cite{lakshminarayanan2017simple}. Our world model adapts these principles to multi-zone industrial kilns using a compact Transformer backbone~\cite{vaswani2017attention} augmented with physical transport attention biases, action monotonicity regularization, and energy-balance residuals.

Model Predictive Path Integral (MPPI) control~\cite{williams2017model,williams2018information} solves nonlinear, non-convex receding-horizon control problems via parallel trajectory sampling and exponential importance weighting, pairing naturally with batched neural world-model inference and non-smooth squared-hinge process constraints. Recent advances strengthen MPPI with robustness guarantees, smooth action generation, and parallelizable physics simulation~\cite{gandhi2021robust,kim2022smooth,pezzato2025sampling}. To suppress high-frequency actuator chatter in large-inertia thermal processes, we combine low-rank zone-grouped spline parameterization, temporally correlated AR(1) colored noise, and bisection-based adaptive inverse-temperature tuning targeting a fixed effective sample size (ESS).

\FloatBarrier
\section{Problem Formulation and Mechanistic Kiln Simulator}
\label{sec:problem}

\subsection{Controlled Plant: 20-Zone Kiln Physics Twin}
\label{sec:twin}

The kiln physics twin (\texttt{RollerKilnSimulator}) is a lumped-parameter nonlinear mechanistic simulator constructed for control algorithm verification. It comprises $N = 20$ independently controlled zones of length $\ell_{\mathrm{zone}} = 3.0\,\mathrm{m}$ (total length $60\,\mathrm{m}$) operating at a control period of $\Delta t = 10\,\mathrm{s}$, partitioned functionally into the entry section (zones 0--5), monitored preheating section (\texttt{PRE}, zones 6--9, $x \in [18, 30)\,\mathrm{m}$), firing section (\texttt{FIRE}, zones 10--14, $x \in [30, 45)\,\mathrm{m}$), and cooling section (zones 15--19). Defining the normalized axial coordinate $f_i = i/(N-1) \in [0, 1]$, each zone has effective thermal capacity $C_{\mathrm{zone},i} = 2.0 \times 10^6\,(1 + 0.3\sin(\pi f_i))\,\mathrm{J/K}$ and maximum burner power $P_{\max,i} = 360 \times 10^3\,(0.6 + 0.8\sin(\pi f_i))\,\mathrm{W}$. The furnace gas temperature $T_i$ in zone $i$ evolves according to the lumped energy balance:
\begin{equation}
  C_{\mathrm{zone},i}\frac{\mathrm{d}T_i}{\mathrm{d}t}
  = P_{\mathrm{in},i} - q_{\mathrm{loss},i} - q_{\mathrm{adj},i} - q_{\mathrm{rad},i} - q_{\mathrm{flue},i} - q_{\mathrm{mat},i},
  \label{eq:kiln_energy}
\end{equation}
where the individual physical mechanisms, mathematical forms, and parameter bases are as follows:
\begin{itemize}
  \item \textbf{Burner heat input:} $P_{\mathrm{in},i} = 0.9\,\eta P_{\max,i}(u_i + 1)/2$ (with $0.9$ combustion thermal efficiency), where the normalized command $u_i \in [-1, 1]$ passes through a first-order actuator lag ($\tau_{\mathrm{act}} = 20\,\mathrm{s}$), deadband ($0.03$), and slew-rate limit ($0.06$/step), and $\eta$ denotes a slow Ornstein--Uhlenbeck fuel calorific value drift.
  \item \textbf{Kiln wall heat loss:} Modeled via Newton's law of cooling using an overall heat-transfer coefficient combining multi-layer wall conduction with external natural convection and radiation:
  \begin{equation}
    q_{\mathrm{loss},i} = k_{\mathrm{loss},i}(T_i - T_{\mathrm{amb}}), \qquad
    k_{\mathrm{loss},i} = 180.0\,(1 + 0.4 f_i)\,\mathrm{W/K}, \qquad
    T_{\mathrm{amb}} = 298\,\mathrm{K}.
  \end{equation}
  The loss conductance increases linearly from $180\,\mathrm{W/K}$ at the inlet to $252\,\mathrm{W/K}$ at the cooling exit, reflecting thinner insulation and enhanced external cooling. At a nominal industrial ceramic firing temperature of $T_i \approx 1473\,\mathrm{K}$ ($\approx 1200\,^\circ\mathrm{C}$), single-zone wall heat loss is approximately $262\,\mathrm{kW}$, matching the steady-state burner power scale so that thermal equilibrium is physically reachable.
  \item \textbf{Adjacent-zone conduction:} Discretized via one-dimensional central-difference (finite-volume) Fourier conduction:
  \begin{equation}
    q_{\mathrm{adj},i} = k_{\mathrm{adj}}(2T_i - T_{i-1} - T_{i+1}) = -k_{\mathrm{adj}}\nabla^2 T_i, \qquad
    k_{\mathrm{adj}} = 750.0\,\mathrm{W/K},
  \end{equation}
  preserving local energy conservation and lumping bidirectional axial heat coupling across open-channel refractory walls, ceramic rollers, and turbulent gas mixing.
  \item \textbf{Inter-zone radiation and counter-current flue gas exchange:} Radiative heat transfer dominates the high-temperature firing section and is modeled via a simplified Hottel zone exchange across adjacent cross-sections of a slender tunnel (aspect ratio $\approx 1.9$):
  \begin{equation}
    q_{\mathrm{rad},i} = \varepsilon_{\mathrm{zone}}\sigma_{\mathrm{SB}} A_{\mathrm{rad}}\,(2T_i^4 - T_{i-1}^4 - T_{i+1}^4), \qquad
    \varepsilon_{\mathrm{zone}} = 0.75,\quad A_{\mathrm{rad}} = 2.0\,\mathrm{m^2},
  \end{equation}
  where $\varepsilon_{\mathrm{zone}}$ lies in the typical effective emissivity range ($0.7$--$0.85$) of combustion gases and refractory linings and $A_{\mathrm{rad}}$ represents the effective cross-sectional radiative area. At the nominal firing temperature above, the linearized radiative conductance $4\varepsilon_{\mathrm{zone}}\sigma_{\mathrm{SB}} A_{\mathrm{rad}} T^3 \approx 1087\,\mathrm{W/K}$ introduces stiffness; Eq.~\eqref{eq:kiln_energy} is therefore integrated using four explicit Euler sub-steps ($h = 2.5\,\mathrm{s}$) for numerical stability. Counter-current flue gas heat exchange is modeled by a first-order upwind advection scheme:
  \begin{equation}
    q_{\mathrm{flue},i} = k_{\mathrm{flue}}(T_i - T_{i+1}), \qquad
    k_{\mathrm{flue}} = 540.0\,\mathrm{W/K},
  \end{equation}
  corresponding to $k_{\mathrm{flue}} = \dot{m}_{\mathrm{flue}} c_{p,\mathrm{flue}}$ (equivalent to $\dot{m}_{\mathrm{flue}} \approx 0.45$--$0.50\,\mathrm{kg/s}$ for flue-gas specific heat $1.1$--$1.2\,\mathrm{kJ/(kg\cdot K)}$), capturing the asymmetric waste-heat preheating induced by counter-current gas flow ($i+1 \to i$) against downstream slab transport ($i \to i+1$).
  \item \textbf{Lagrangian ceramic slabs and material heat absorption:} Discrete ceramic slabs spaced at $1.5\,\mathrm{m}$ move at roller speed $v = v_{\mathrm{base}}(1 + 0.3\,dv)$ ($v_{\mathrm{base}} = 0.02\,\mathrm{m/s}$). Each slab is modeled by a two-node surface/core thermal model ($\varepsilon = 0.85$, $k_{\mathrm{cond}} = 1.5\,\mathrm{W/(m\cdot K)}$, $h_{\mathrm{conv}} = 25.0\,\mathrm{W/(m^2\cdot K)}$, $\rho = 2400\,\mathrm{kg/m^3}$, $c_p = 900\,\mathrm{J/(kg\cdot K)}$, half-thickness $\delta = 0.012\,\mathrm{m}$). The heat absorbed by slabs currently inside zone $i$ ($\mathcal{S}_i$) feeds back to the gas energy balance via $q_{\mathrm{mat},i} = \sum_{m \in \mathcal{S}_i} k_{\mathrm{mat}}(T_i - T_{s,m})$ with $k_{\mathrm{mat}} = 360.0\,\mathrm{W/K}$.
\end{itemize}

\noindent\textbf{Parameter scaling rationale and modeling assumptions:} The thermal parameters above are anchored to typical magnitudes of a 60\,m, 20-zone gas-fired industrial roller kiln, with burner powers and heat-transfer conductances uniformly scaled by $3\times$ relative to a slow baseline (mathematically equivalent to scaling thermal capacity by $1/3$ while preserving steady-state temperature profiles). This yields a lightweight/medium-mass kiln with a 10--20\,min thermal time constant, ensuring an identifiable action-response signal-to-noise ratio under a $\Delta t = 10\,\mathrm{s}$ control cycle and $\sigma = 0.5\,\mathrm{K}$ thermocouple noise. In the firing section, effective conductances satisfy ``inter-zone radiation ($\sim 1087\,\mathrm{W/K}$) $>$ adjacent conduction ($750\,\mathrm{W/K}$) $>$ counter-current flue gas ($540\,\mathrm{W/K}$) $>$ wall loss ($180$--$252\,\mathrm{W/K}$),'' reflecting strong internal axial coupling and well-insulated walls. Four engineering simplifications must be noted: (1)~furnace gas and refractory lining are lumped into a single thermal capacity without separating fast gas dynamics from slow masonry storage; (2)~counter-current flue-gas mass flow is assumed uniform along the kiln without modeling burner-dependent combustion gas addition or rapid-cooling air extraction; (3)~inter-zone radiation is truncated to immediate neighbors, omitting long-range view factors and non-gray gas radiation matrices; and (4)~axial difference operators wrap around at the kiln endpoints (zones 0 and 19), whereas control evaluation focuses on the interior preheating (zones 6--9) and firing (zones 10--14) sections; future high-fidelity revisions will replace endpoint wrapping with physical adiabatic/Dirichlet boundary conditions. These simplifications are appropriate for control algorithm benchmarking but should not be conflated with high-fidelity 3D CFD kiln design models.

\begin{figure}[!htbp]
  \centering
  \includegraphics[width=\textwidth]{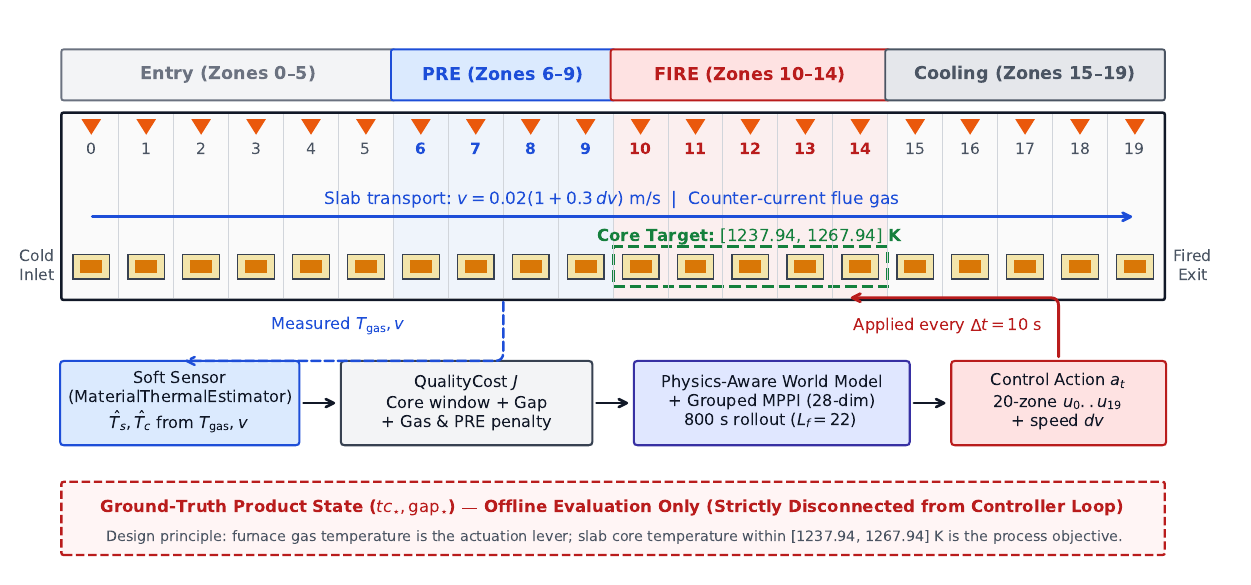}
  \caption{Physical layout of the 20-zone roller kiln (total length 60\,m, 3.0\,m per zone, $\Delta t = 10\,\mathrm{s}$) and closed-loop control architecture. The controller accesses only measured furnace gas temperatures, roller speed, and Eulerian soft-sensor estimates; ground-truth slab core states ($tc_{\star}$, $\mathrm{gap}_{\star}$) are strictly disconnected from the control loop and used solely for offline evaluation.}
  \label{fig:arch}
\end{figure}

\subsection{Closed-Loop Information Flow and Truth Isolation}
\label{sec:isolation}

As shown in Fig.~\ref{fig:arch}, at each control cycle the controller reads noisy measured furnace gas temperatures $T_{\mathrm{gas}}$ and roller speed $v$, updates the Eulerian soft sensor to obtain surface and core temperature estimates $(\hat{T}_s, \hat{T}_c)$ and gradient estimate $\hat{g}$, rolls out future furnace temperatures under candidate action sequences via the world model, propagates the soft sensor along each predicted trajectory, evaluates candidate costs, and executes the first step of the updated grouped MPPI plan. The controller never observes the ground-truth slab core temperature $tc_{\star}$ or true surface-to-core gradient $\mathrm{gap}_{\star} \triangleq \Delta T_{\mathrm{gap},\star} = T_{s,\star} - T_{c,\star}$, both of which are used strictly for offline evaluation.

\subsection{Observation Definition}
\label{sec:obs}

Controller-accessible observations consist of zone-wise measured gas temperatures $T_{\mathrm{gas}}$, roller speed $v$, and soft-sensor estimates $\hat{T}_s, \hat{T}_c$ driven solely by $(T_{\mathrm{gas}}, v)$ (corresponding to three normalized temperature channels in the world-model input, augmented with zone burner commands $u_i$ and roller speed offset $dv$). Ground-truth states $tc_{\star}$ and $\mathrm{gap}_{\star}$ never enter the feedback loop and are used solely to compute offline performance metrics such as core-window occupancy, under-firing counts, and $\mathrm{gap44}$.

\FloatBarrier
\section{Physics-Aware World Model and Grouped MPPI Control}
\label{sec:method}

\subsection{Physics-Aware Spatio-Temporal World Model}
\label{sec:wm}

\subsubsection{Input--Output Interface, Multi-Scale Horizon, and Spatio-Temporal Tokenization}
Given a normalized history window $h_{t-L_{\mathrm{hist}}:t} \in \mathbb{R}^{L_{\mathrm{hist}} \times N \times 5}$ whose 5 channels comprise $(T_{\mathrm{gas}}, \hat{T}_s, \hat{T}_c)$ normalized via $(T - 1000)/500$, burner actions $u_i$, and broadcast roller speed offset $dv$, together with a candidate future action sequence $A \in \mathbb{R}^{L_{\mathrm{fut}} \times (N+1)}$, \texttt{PhysicsAwareWorldModel} predicts multi-step furnace gas trajectories:
\begin{equation}
  (\mu, \sigma^2) = f_\phi(h_{t-L_{\mathrm{hist}}:t}, A).
\end{equation}
To cover an $800\,\mathrm{s}$ ($h_{\mathrm{raw}} = 80$) horizon efficiently, \texttt{MultiScaleAggregator} retains the first 10 fine steps at $10\,\mathrm{s}$ resolution, followed by 11 coarse time bins of $60\,\mathrm{s}$ each (6 raw steps per bin) and a final $40\,\mathrm{s}$ coarse bin (4 raw steps), yielding $L_{\mathrm{fut}} = 22$ future slices per zone ($10\times 10 + 11\times 60 + 40 = 800\,\mathrm{s}$).

During spatio-temporal tokenization, the $N = 20$ zones are flattened across time and space into a unified sequence of hidden dimension $d_{\mathrm{model}} = 128$:
\begin{itemize}
  \item \textbf{History observation tokens ($L_{\mathrm{hist}} \times N = 200$ tokens):} The 5-dimensional normalized history is linearly projected to $d_{\mathrm{model}}$ and summed with learnable zone spatial embeddings $E_{\mathrm{zone}} \in \mathbb{R}^{N \times d_{\mathrm{model}}}$ and history temporal embeddings $E_{\mathrm{hist}} \in \mathbb{R}^{L_{\mathrm{hist}} \times d_{\mathrm{model}}}$:
  \begin{equation}
    H = \mathrm{Linear}_{5 \to d}(h_{t-L_{\mathrm{hist}}:t}) + E_{\mathrm{zone}} + E_{\mathrm{hist}} \in \mathbb{R}^{B \times L_{\mathrm{hist}} \times N \times d_{\mathrm{model}}}.
  \end{equation}
  \item \textbf{Action-conditioned future query tokens ($L_{\mathrm{fut}} \times N = 440$ tokens):} To capture the integral effect of sustained unilateral burner actions under large thermal inertia, each zone's future action $u_{\ell,i}$, broadcast speed offset $dv_\ell$, and their scaled cumulative integrals $u^{\mathrm{cum}}_{\ell,i} = \frac{1}{10}\sum_{k=1}^{\ell} u_{k,i}$ and $dv^{\mathrm{cum}}_\ell = \frac{1}{10}\sum_{k=1}^{\ell} dv_k$ are concatenated into a 4-dimensional feature, linearly projected, and added to learnable future query parameters $Q_{\mathrm{fut}} \in \mathbb{R}^{L_{\mathrm{fut}} \times N \times d_{\mathrm{model}}}$:
  \begin{equation}
    F = Q_{\mathrm{fut}} + \mathrm{Linear}_{4 \to d}\!\left([u,\, dv,\, u^{\mathrm{cum}},\, dv^{\mathrm{cum}}]\right) \in \mathbb{R}^{B \times L_{\mathrm{fut}} \times N \times d_{\mathrm{model}}}.
  \end{equation}
\end{itemize}
Flattening and concatenating both streams yields the backbone input $x^{(0)} = [\mathrm{vec}(H)\,\|\,\mathrm{vec}(F)] \in \mathbb{R}^{B \times 640 \times 128}$. This non-autoregressive query formulation outputs the full 800\,s horizon in a single forward pass, avoiding autoregressive error compounding while matching the batched GPU inference required for $K = 256$ MPPI rollouts.

\subsubsection{Pre-LN Spatio-Temporal Attention Backbone and Physical Transport Bias}
\begin{figure}[!htbp]
  \centering
  \includegraphics[width=\textwidth]{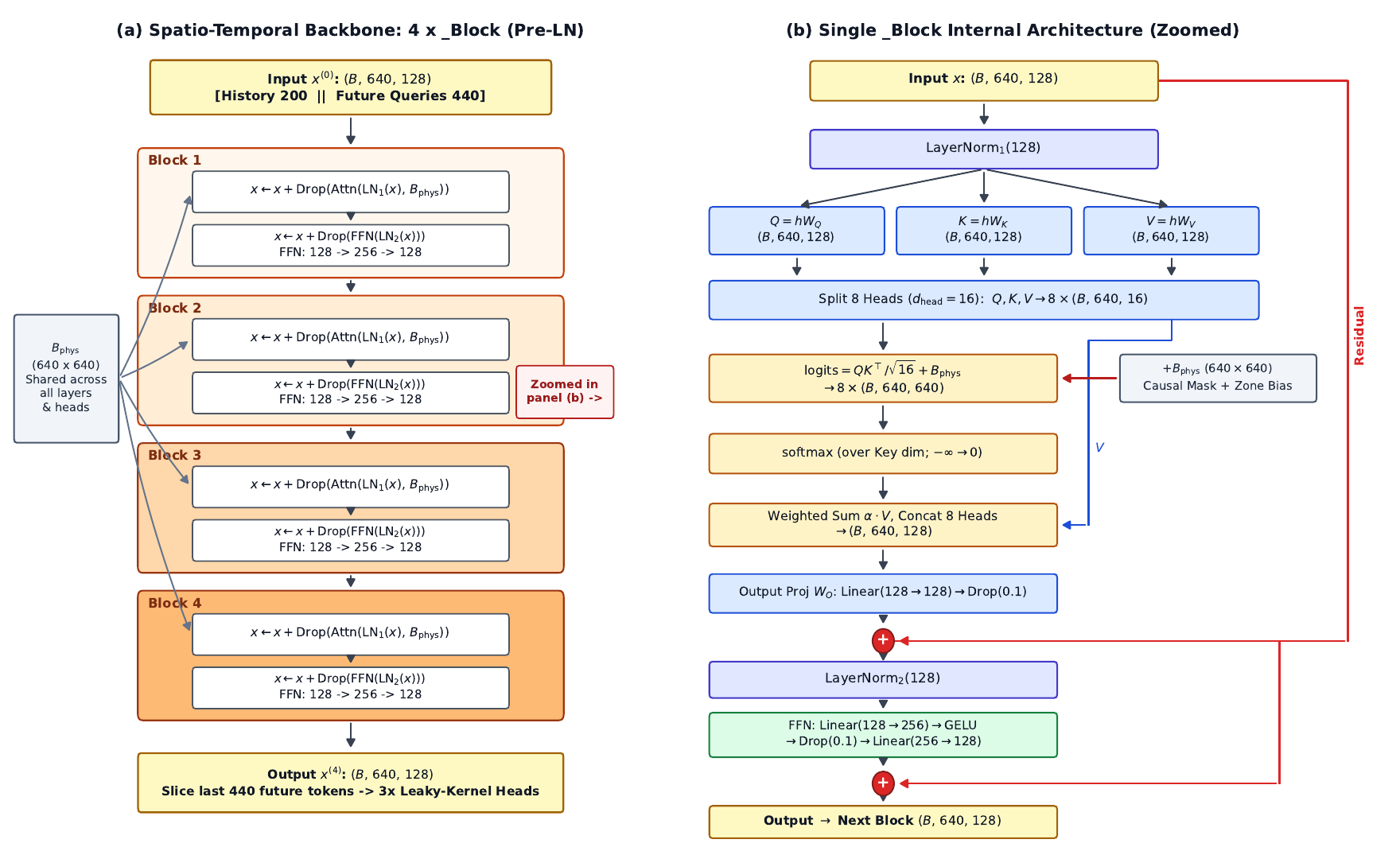}
  \caption{Spatio-temporal Transformer backbone of the world model. (a)~Four stacked Pre-LN spatio-temporal blocks (labeled \texttt{\_Block}) processing 200 history tokens and 440 action-conditioned future query tokens, with the static physical bias $B_{\mathrm{phys}}$ ($640\times 640$) shared across all layers and heads; only the final 440 future tokens are passed to the three-head predictor. (b)~Detailed internal structure of a single block, showing Pre-LN multi-head self-attention (8 heads, $d_{\mathrm{head}}=16$, additive $B_{\mathrm{phys}}$), output projection $W_O$, $2\times$ GELU feed-forward sub-layer, and residual connections.}
  \label{fig:wm_backbone}
\end{figure}

As shown in Fig.~\ref{fig:wm_backbone}, the backbone stacks 4 identical Pre-LN spatio-temporal attention blocks (ST-Block, labeled \texttt{\_Block} in Fig.~\ref{fig:wm_backbone}) with $d_{\mathrm{model}} = 128$, 8 attention heads ($d_{\mathrm{head}} = 16$), feed-forward expansion factor $2$, and $\mathrm{Dropout} = 0.1$. Layer $m \in \{1,\dots,4\}$ consists of two pre-normalized residual sub-layers:
\begin{equation}
  \begin{aligned}
    \tilde{x}^{(m)} &= x^{(m-1)} + \mathrm{Drop}\!\left(\mathrm{MHA}\!\left(\mathrm{LN}_1(x^{(m-1)}),\, B_{\mathrm{phys}}\right)\right), \\
    x^{(m)} &= \tilde{x}^{(m)} + \mathrm{Drop}\!\left(\mathrm{FFN}\!\left(\mathrm{LN}_2(\tilde{x}^{(m)})\right)\right).
  \end{aligned}
  \label{eq:preln_block}
\end{equation}
In multi-head self-attention, inputs are projected to $Q, K, V \in \mathbb{R}^{B \times 640 \times 128}$ and split into 8 heads. The same static physical bias matrix $B_{\mathrm{phys}} \in \mathbb{R}^{640 \times 640}$ is added to every head's scaled dot-product logits, $\mathrm{logits} = QK^\top/\sqrt{16} + B_{\mathrm{phys}} \in \mathbb{R}^{B \times 8 \times 640 \times 640}$, followed by $\mathrm{softmax}$ over the key dimension (strictly zeroing $-\infty$ entries), value aggregation, head concatenation, output projection $W_O: 128 \to 128$, and $\mathrm{Dropout}(0.1)$. The feed-forward sub-layer uses $\mathrm{Linear}(128 \to 256) \to \mathrm{GELU} \to \mathrm{Dropout}(0.1) \to \mathrm{Linear}(256 \to 128)$. Compared with Post-LN, Pre-LN stabilizes gradient flow in shallow lightweight backbones. After 4 layers, only the trailing 440 future tokens of $x^{(4)}$ are sliced and reshaped to $(B, L_{\mathrm{fut}}, N, 128)$ for the prediction heads.

\begin{figure}[!htbp]
  \centering
  \includegraphics[width=\textwidth]{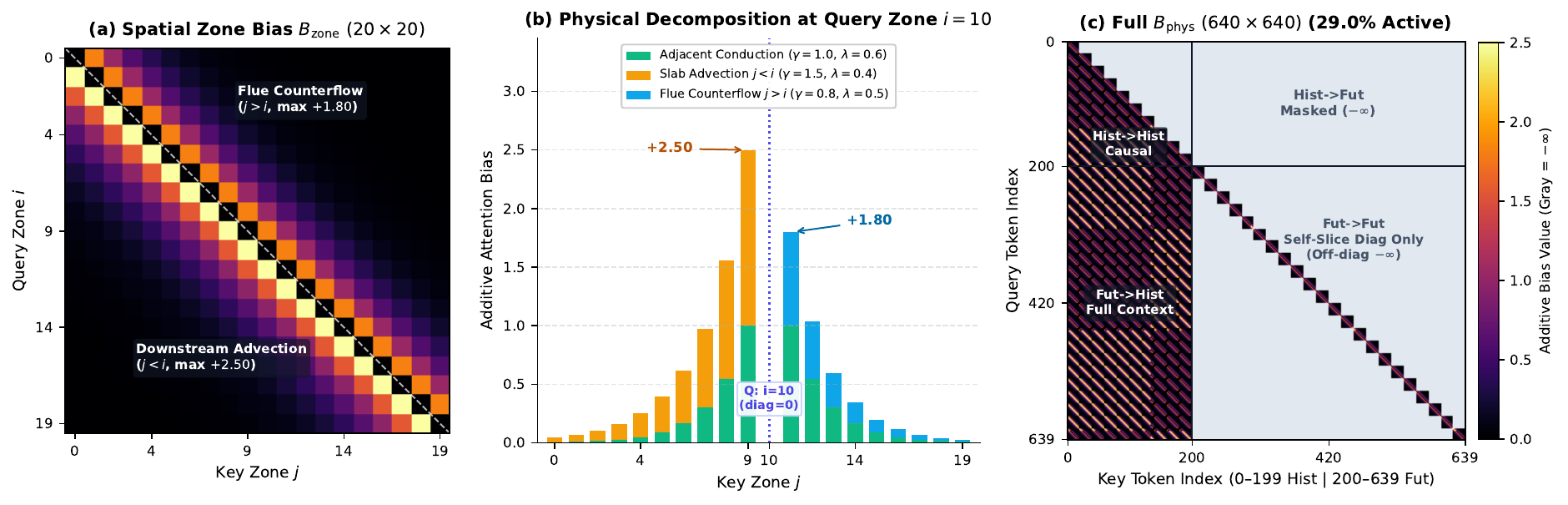}
  \caption{Decomposition and visualization of the physical transport attention bias $B_{\mathrm{phys}}$. (a)~$20\times 20$ spatial zone bias $B_{\mathrm{zone}}$, showing stronger downstream slab advection (lower triangle, peak $+2.50$) than counter-current flue-gas preheating (upper triangle, peak $+1.80$), with zero diagonal; (b)~1D physical component breakdown at firing-zone inlet $i=10$; (c)~full $640\times 640$ additive bias matrix $B_{\mathrm{phys}}$, where gray denotes $-\infty$ masked entries ($71.0\%$) and colored entries denote active connections ($29.0\%$) across the four temporal quadrants.}
  \label{fig:bphys}
\end{figure}

The additive physical transport bias $B_{\mathrm{phys}}$ combines a \textbf{spatial zone topology bias} with a \textbf{slice-level temporal visibility mask}:
\begin{enumerate}
  \item \textbf{Asymmetric spatial zone bias $B_{\mathrm{zone}} \in \mathbb{R}^{20 \times 20}$:} Diagonal entries are set to $B_{\mathrm{zone}}(i,i) = 0$ (self-zone attention is purely data-driven). For any $i \neq j$ with zone distance $d = |i - j|$, the prior bias for query zone $i$ attending to key zone $j$ is
  \begin{equation}
    B_{\mathrm{zone}}(i, j) = \gamma_{\mathrm{adj}} e^{-\lambda_{\mathrm{adj}}(d-1)}
    + \mathbb{I}(j < i)\,\gamma_{\mathrm{adv}} e^{-\lambda_{\mathrm{adv}}(d-1)}
    + \mathbb{I}(j > i)\,\gamma_{\mathrm{flue}} e^{-\lambda_{\mathrm{flue}}(d-1)},
    \label{eq:bzone}
  \end{equation}
  where $\mathbb{I}(\cdot)$ is the indicator function, symmetric neighbor conduction takes $(\gamma_{\mathrm{adj}}, \lambda_{\mathrm{adj}}) = (1.0, 0.6)$, downstream slab enthalpy advection takes $(\gamma_{\mathrm{adv}}, \lambda_{\mathrm{adv}}) = (1.5, 0.4)$, and counter-current flue gas exchange takes $(\gamma_{\mathrm{flue}}, \lambda_{\mathrm{flue}}) = (0.8, 0.5)$. The resulting matrix is markedly asymmetric: the lower triangle (downstream attending upstream, $j < i$) peaks at $+2.50$ with slower decay, encoding dominant slab advection, whereas the upper triangle ($j > i$) peaks at $+1.80$, encoding counter-current flue-gas preheating.
  \item \textbf{Four-quadrant slice-level temporal visibility mask $M_{\mathrm{time}} \in \{0, -\infty\}^{32 \times 32}$:} Let $T = L_{\mathrm{hist}} + L_{\mathrm{fut}} = 32$. Visibility from query slice $t$ to key slice $s$ is defined as
  \begin{equation}
    M_{\mathrm{time}}(t, s) =
    \begin{cases}
      0, & (t < L_{\mathrm{hist}},\ s \le t)\ \lor\ (t \ge L_{\mathrm{hist}},\ s < L_{\mathrm{hist}})\ \lor\ (t \ge L_{\mathrm{hist}},\ s = t), \\
      -\infty, & \text{otherwise}.
    \end{cases}
    \label{eq:mtime}
  \end{equation}
  Partitioned by history/future, this forms four quadrants: history--history is strictly causal (lower triangular); history--future is masked to $-\infty$ to prevent future action leakage; future--history is all $0$ so every future query accesses full historical thermal inertia; and future--future retains only the main diagonal (permitting intra-slice spatial coupling across the 20 zones while blocking cross-slice future interference).
\end{enumerate}
Expanding $M_{\mathrm{time}}$ block-wise by $N \times N$ and adding $B_{\mathrm{zone}}$ while preserving $-\infty$ masks yields $B_{\mathrm{phys}}[q=(t,i),\, k=(s,j)] = M_{\mathrm{time}}(t,s) + B_{\mathrm{zone}}(i,j) \in \mathbb{R}^{640 \times 640}$ (Fig.~\ref{fig:bphys}). Out of $409{,}600$ token pairs, exactly $297/1024 \approx 29.0\%$ ($118{,}800$) are active visible connections, while the remaining $71.0\%$ receive strictly zero softmax weight.

\subsubsection{Continuous-Time Leaky-Kernel Multi-Head Prediction and Uncertainty Decomposition}
The 440 future tokens feed three independently seeded lightweight prediction heads (\texttt{head\_seeds} $= (17, 101, 20260707)$). Each head applies $\mathrm{LayerNorm}(128) \to \mathrm{Linear}(128 \to 64) \to \mathrm{GELU} \to \mathrm{Linear}(64 \to 2)$ to emit a temperature increment $\Delta T_{h,k,n}$ and a log-variance $\log \sigma^2_{h,k,n}$ clamped to $[-8.0, 2.0]$ for each future bin and zone. Anchored at the latest measured furnace temperature $T_{\mathrm{last}}$, absolute temperatures and cumulative aleatoric variances are integrated via a continuous-time leaky exponential kernel with learnable time constants $\tau_h$ (initialized to $1972\,\mathrm{s}$, corresponding to $\exp(-60/1972) \approx 0.97$ across a $60\,\mathrm{s}$ coarse bin):
\begin{equation}
  \begin{aligned}
    \hat{T}_{h,\ell,n} &= T_{\mathrm{last},n} + \sum_{k \le \ell} \exp\!\left(-\frac{t_\ell - t_k}{\tau_h}\right) \Delta T_{h,k,n}, \\
    \mathrm{Var}_{\mathrm{cum},h,\ell,n} &= \sum_{k \le \ell} \exp\!\left(-2\frac{t_\ell - t_k}{\tau_h}\right) \sigma^2_{h,k,n}.
  \end{aligned}
  \label{eq:leaky_kernel}
\end{equation}
Evaluating the kernel at each bin's true physical end time $t_\ell$ enforces first-order thermal saturation under sustained heating while preventing effective time-constant discontinuities at the fine-to-coarse bin boundary. A single forward pass produces both the ensemble mean $\mu = \frac{1}{H}\sum_{h=1}^{H} \hat{T}_h$ and total predictive variance $\sigma^2 = \mathrm{Var}_h(\hat{T}_h) + \frac{1}{H}\sum_{h=1}^{H} \mathrm{Var}_{\mathrm{cum},h}$ (epistemic plus mean cumulative aleatoric variance). The entire network contains \textbf{617{,}417 trainable parameters} (4.14\,MB in FP32).

\subsubsection{Training Strategy}
Direct open-loop or autoregressive MSE training on slow thermal trajectories is easily dominated by unforced drift, yielding weak action sensitivity. We therefore adopt four training mechanisms: (1)~open-loop steady-state relaxation prior to excitation; (2)~\textbf{counterfactual action-fork pairs} branched from identical simulator snapshots under frozen calorific-value noise $\eta$ with contrasting actions $(a^+, a^-)$, supervised by a response-difference loss $\mathcal{L}_{\mathrm{resp}} = \mathbb{E}\big[\|(\hat{T}(a^+) - \hat{T}(a^-)) - (T^+ - T^-)\|_2^2\big]$ that cancels unforced drift; (3)~physics regularizers comprising an action monotonicity penalty $\mathcal{L}_{\mathrm{mono}} = \mathbb{E}\big[[\hat{T}(a^-) - \hat{T}(a^+)]_+\big]$ (applying $\pm 0.3$ burner perturbations on random probe zones to penalize non-physical cooling under increased fuel), an energy-balance residual
\begin{equation}
  \mathcal{L}_{\mathrm{energy}} = \mathbb{E}\!\left[\left(\frac{\Delta \hat{T} - \frac{\Delta t_\ell}{C_{\mathrm{zone}}}(P_{\mathrm{in}} - q_{\mathrm{loss}} - q_{\mathrm{coup}})}{T_{\mathrm{scale}}}\right)^2\right],
\end{equation}
and a weak-form trend constraint $\mathcal{L}_{\mathrm{trend}} = \mathbb{E}\big[[-\Delta \bar{P}\cdot \Delta \bar{T}]_+\big]$; and (4)~two-phase training, where Phase~1 (first 60\% of steps) optimizes bootstrap-weighted multi-head MSE and Phase~2 performs Gaussian negative log-likelihood (NLL) variance calibration. The released checkpoint (\nolinkurl{ckpt_v13_steady.pt.phase1.pt}) is saved at the end of Phase~1 ($w_{\mathrm{anchor}} = 2.0,\ w_{\mathrm{steady}} = 1.0$) to preserve sharp mean action responses.

\subsection{Two-Node Eulerian Soft Sensor}
\label{sec:soft}

Along every candidate trajectory, the cost module propagates a lightweight two-node Eulerian thermal soft sensor ($\varepsilon = 0.72$, $k_{\mathrm{cond}} = 1.15\,\mathrm{W/(m\cdot K)}$, $h_{\mathrm{conv}} = 19.0\,\mathrm{W/(m^2\cdot K)}$), deliberately mismatched from the twin's true slab parameters to reflect plant--model mismatch. Defining the linearized radiative coefficient $h_{\mathrm{rad}} = 4\varepsilon\sigma_{\mathrm{SB}} T_{\mathrm{ref}}^3$ ($T_{\mathrm{ref}} = 1300\,\mathrm{K}$, $\sigma_{\mathrm{SB}} = 5.67 \times 10^{-8}\,\mathrm{W/(m^2\cdot K^4)}$) and half-thickness thermal mass $M_{\mathrm{half}} = \rho\delta c_p$, at each prediction step $\ell$ the soft sensor is driven solely by the world-model predicted gas temperature $T_{\ell,i}$ (denormalized $\mu_{\ell,i}$) and candidate roller speed $v_\ell = v_{\mathrm{base}}(1 + 0.3\,dv_\ell)$, first updating zone-wise surface and core temperatures via explicit Euler integration:
\begin{equation}
  \begin{aligned}
    q_{\mathrm{in},i} &= (h_{\mathrm{conv}} + h_{\mathrm{rad}})(T_{\ell,i} - T_{s,i}), \qquad
    q_{\mathrm{cond},i} = \frac{k_{\mathrm{cond}}}{\delta}(T_{s,i} - T_{c,i}), \\
    T_{s,i}^{\mathrm{tmp}} &= T_{s,i} + \frac{q_{\mathrm{in},i} - q_{\mathrm{cond},i}}{M_{\mathrm{half}}}\Delta t, \qquad
    T_{c,i}^{\mathrm{tmp}} = T_{c,i} + \frac{q_{\mathrm{cond},i}}{M_{\mathrm{half}}}\Delta t,
  \end{aligned}
  \label{eq:soft_heat}
\end{equation}
followed by first-order upwind axial advection with advection ratio $r_{\mathrm{adv}} = \mathrm{clip}(v_\ell \Delta t / \ell_{\mathrm{zone}},\, 0,\, 1)$:
\begin{equation}
  T_{s,i} \leftarrow (1 - r_{\mathrm{adv}}) T_{s,i}^{\mathrm{tmp}} + r_{\mathrm{adv}} T_{s,\max(i-1,0)}^{\mathrm{tmp}}, \qquad
  T_{c,i} \leftarrow (1 - r_{\mathrm{adv}}) T_{c,i}^{\mathrm{tmp}} + r_{\mathrm{adv}} T_{c,\max(i-1,0)}^{\mathrm{tmp}},
  \label{eq:soft_adv}
\end{equation}
and finally adding a static offset $\mathrm{bias}_K = 20\,\mathrm{K}$ with exponential moving average (EMA) smoothing ($\alpha_{\mathrm{ema}} = 0.35$):
\begin{equation}
  \hat{T}_s \leftarrow \alpha_{\mathrm{ema}} \hat{T}_s + (1 - \alpha_{\mathrm{ema}})(T_s + \mathrm{bias}_K), \qquad
  \hat{T}_c \leftarrow \alpha_{\mathrm{ema}} \hat{T}_c + (1 - \alpha_{\mathrm{ema}})(T_c + \mathrm{bias}_K).
  \label{eq:soft_ema}
\end{equation}
Spatial averaging over the firing section (zones 10--14) yields the estimated firing-zone core temperature $\hat{t}_\ell = \mathrm{mean}_{i\in\mathrm{FIRE}}(\hat{T}_{c,i})$ and surface-to-core gradient $\hat{g}_\ell = \mathrm{mean}_{i\in\mathrm{FIRE}}(\hat{T}_{s,i} - \hat{T}_{c,i})$.

\noindent\textbf{Provenance of static calibration offsets ($\mathrm{bias}_K$ and $c$):} Strict online truth isolation guarantees that no controller reads $tc_{\star}$ or $\mathrm{gap}_{\star}$ during any closed-loop rollout or evaluation seed. By contrast, two scalar offsets were determined offline prior to evaluation to emulate periodic kiln-tracker thermocouple audits in industrial practice: (1)~$\mathrm{bias}_K = +20\,\mathrm{K}$ was selected once on a separate exploratory seed (seed 1005, disjoint from all evaluation seeds) by aligning the mismatched Eulerian core estimate against a Gas-PID reference trajectory (reducing mean core bias from $-18.41\,\mathrm{K}$ to $+1.40\,\mathrm{K}$; note that open-loop reference alignment does not guarantee zero closed-loop bias under altered control trajectories), and is held identically fixed across all soft-sensor-equipped arms (SS-PID, LQ-MPC, and WM-MPPI); and (2)~the gradient level offset $c = 15.4\,\mathrm{K}$ was estimated offline from diagnostic residual audits solely for the controlled S0-vs.-S1 bias-calibration study in Section~\ref{sec:h2} and is disabled ($c = 0$) in all other benchmarks.

\subsection{Quality-Oriented Grouped MPPI Controller}
\label{sec:mppi}

\subsubsection{Grouped Spline Action Parameterization}
Direct sampling over the raw $L_{\mathrm{fut}} \times (N+1) = 462$-dimensional action space suffers from high variance. \texttt{GroupedMPPI} compresses the search space to a 28-dimensional knot vector $\theta \in \mathbb{R}^{28}$: the 20 zones are grouped into $G = 6$ physically contiguous segments ($\{0\text{--}3\}$, $\{4\text{--}5\}$, $\{6\text{--}9\}$, $\{10\text{--}12\}$, $\{13\text{--}14\}$, $\{15\text{--}19\}$) with 4 temporal spline knots per group (24 dimensions) plus 4 global roller-speed knots (4 dimensions), expanded into full action trajectories via $A = \mathrm{clip}(\theta M^\top, -1, 1)$. Zeroing the speed columns of $M$ strictly freezes roller speed ($dv \equiv 0$), which is enforced across all closed-loop comparisons in this paper.

\subsubsection{Sampling, Annealing Iterations, and ESS-Adaptive Temperature}
At each $10\,\mathrm{s}$ control step, MPPI executes $n_{\mathrm{iter}} = 6$ iterations, sampling $K = 256$ trajectories perturbed by temporally correlated AR(1) colored noise ($\beta = 0.7$) whose standard deviation anneals geometrically from $\sigma_{\mathrm{init}} = 0.15$ to $\sigma_{\mathrm{final}} = 0.03$. To prevent softmax weight collapse across varying cost scales, each iteration solves for the inverse temperature $\lambda$ via 30-step geometric bisection such that the effective sample size $\mathrm{ESS} = (\sum_k w_k^2)^{-1} \approx 16$. After exponential importance weighting and spline expansion, only the first action step is applied in receding-horizon fashion.

\subsubsection{Process-Aligned Quality Cost}
Rather than tracking furnace gas setpoints directly, the controller downgrades gas temperature deviations to deadband-tolerant constraints and optimizes the soft-sensor core temperature toward the target firing window:
\begin{equation}
  \begin{aligned}
  J_{\mathrm{quality}} = \frac{1}{100 L_{\mathrm{fut}}} \sum_{\ell=1}^{L_{\mathrm{fut}}} \Big(
    &w_{\mathrm{win}} [t_{\mathrm{lo}} - \hat{t}_\ell]_+^2
    + w_{\mathrm{hi}} [\hat{t}_\ell - t_{\mathrm{hi}}]_+^2
    + w_{\mathrm{mid}} (\hat{t}_\ell - t_{\mathrm{mid}})^2 \\
    &+ w_{\mathrm{gap}} [\hat{g}_\ell - 44]_+^2
    + w_{\mathrm{gas}} \mathcal{R}_{\mathrm{gas}}(\ell)
    + w_{\mathrm{pre,max}} \mathcal{R}_{\mathrm{pre}}(\ell)
  \Big),
  \end{aligned}
  \label{eq:qcost}
\end{equation}
where $[x]_+ = \max(x, 0)$, $[t_{\mathrm{lo}}, t_{\mathrm{hi}}] = [1237.94,\, 1267.94]\,\mathrm{K}$, and $t_{\mathrm{mid}} = 1252.94\,\mathrm{K}$. The kiln-wide mean squared gas excursion beyond deadband $\varepsilon_{\mathrm{gas}} = 8\,\mathrm{K}$ is $\mathcal{R}_{\mathrm{gas}}(\ell) = \frac{1}{N}\sum_{z=0}^{N-1}[|T_{\ell,z} - sp_{\ell,z}| - \varepsilon_{\mathrm{gas}}]_+^2$, and $\mathcal{R}_{\mathrm{pre}}(\ell) = \max_{z \in \mathrm{PRE}} [|T_{\ell,z} - sp_{\ell,z}| - \varepsilon_{\mathrm{gas}}]_+^2$ is the bilateral worst-zone preheating penalty with $w_{\mathrm{pre,max}} \in \{0,\ 0.5,\ 1.0\}$ in the preheating weight study. The remaining weights are set to $w_{\mathrm{win}} = 1$ (under-firing), $w_{\mathrm{hi}} = 8$ (over-firing), $w_{\mathrm{mid}} = 4$ (window-center anchoring), $w_{\mathrm{gap}} = 1$ (gradient $> 44\,\mathrm{K}$), and $w_{\mathrm{gas}} = 4$ (kiln-wide gas tolerance).

\subsubsection{Total Objective Function}
The total MPPI objective is $J = J_{\mathrm{base}} + J_{\mathrm{quality}}$, where the base cost $J_{\mathrm{base}}$ comprises temporal smoothness, first-step slew rate, trust-region regularization, and predictive uncertainty penalization:
\begin{equation}
  \begin{aligned}
    J_{\mathrm{base}} &= w_{\mathrm{smooth}}\,\mathrm{mean}\!\left((A_{2:L_{\mathrm{fut}}} - A_{1:L_{\mathrm{fut}}-1})^2\right)
    + w_{du}\,\mathrm{mean}\!\left((A_1 - a_{\mathrm{ref}})^2\right) \\
    &\quad + w_{\mathrm{trust}}\,\mathrm{mean}\!\left((A - a_{\mathrm{ref}})^2\right)
    + \gamma_{\mathrm{unc}}\,\mathrm{mean}\!\left(\omega_\ell \sigma^2_\ell\right),
  \end{aligned}
  \label{eq:jbase}
\end{equation}
with previous executed action $a_{\mathrm{ref}}$, horizon discount weights $\omega_\ell$ decaying linearly from $1.0$ to $0.5$, $w_{\mathrm{smooth}} = 0.2$, $w_{du} = 1.0$, $w_{\mathrm{trust}} = 0.02$, $\gamma_{\mathrm{unc}} = 0.5$, and direct gas-tracking weight $w_{\mathrm{track}} = 0$. Note that the uncertainty term consumes the total variance $\sigma^2_\ell$ output by the world model; because the Phase~1 checkpoint precedes Phase~2 NLL calibration, this term includes both the three-head epistemic variance and an uncalibrated aleatoric component.

\subsubsection{End-to-End Coupling of Prediction Heads, Soft Sensor, and Grouped MPPI}
\begin{figure}[!htbp]
  \centering
  \includegraphics[width=\textwidth]{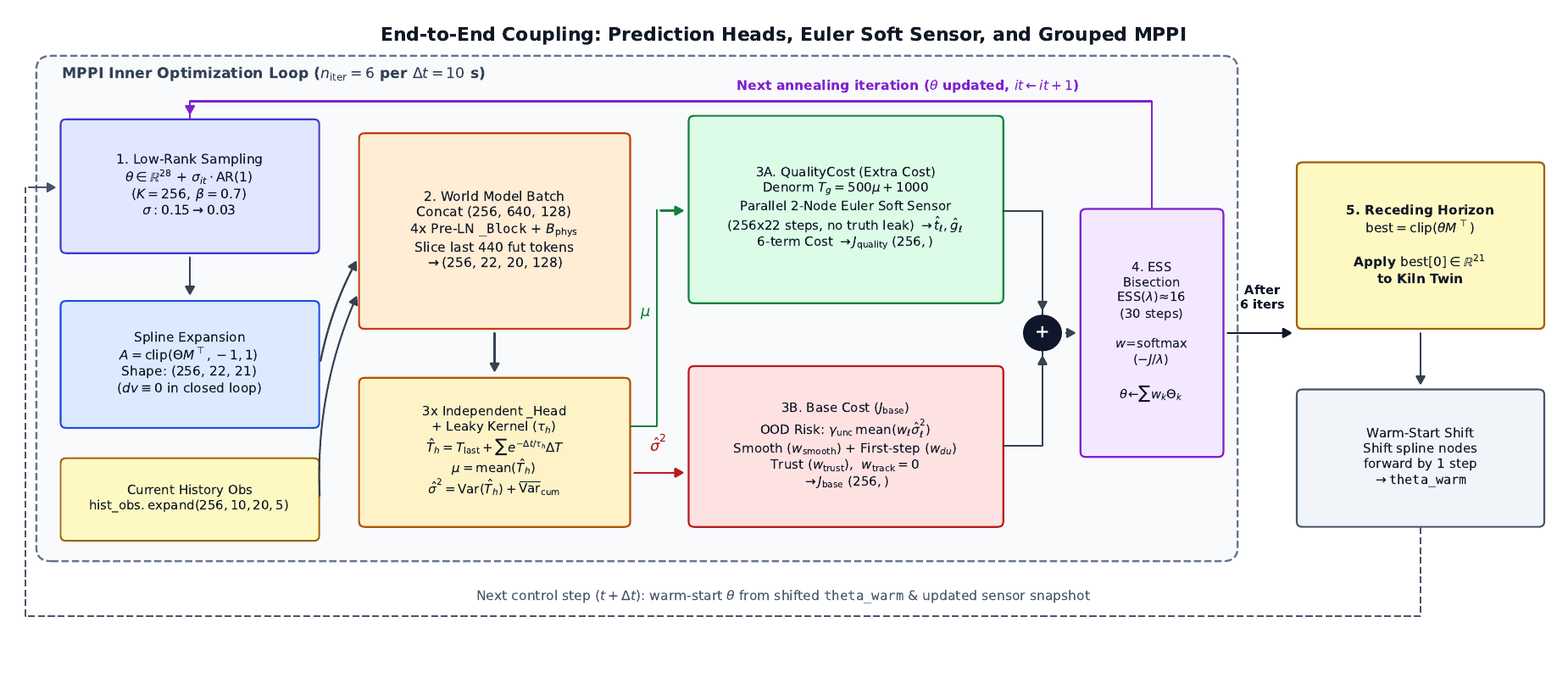}
  \caption{End-to-end single-step ($\Delta t = 10\,\mathrm{s}$) dataflow coupling the three leaky-kernel prediction heads, the parallel two-node Eulerian soft sensor, and the grouped MPPI optimizer across 6 annealing iterations. Total predictive variance $\sigma^2$ (labeled $\hat{\sigma}^2$ in the diagram, summing epistemic variance and mean cumulative aleatoric variance) feeds OOD risk penalization in $J_{\mathrm{base}}$, while mean gas predictions $\mu$ drive soft-sensor rollouts for $J_{\mathrm{quality}}$.}
  \label{fig:mppi_coupling}
\end{figure}

Fig.~\ref{fig:mppi_coupling} illustrates the single-step ($\Delta t = 10\,\mathrm{s}$) dataflow coupling the world-model prediction heads, Eulerian soft sensor, and grouped MPPI planner across 6 inner annealing iterations:
\begin{enumerate}
  \item \textbf{Batched forward pass and dual-channel output routing:} The current history is zero-copy broadcast to $K = 256$ copies and evaluated jointly with the expanded candidate actions $A \in \mathbb{R}^{256 \times 22 \times 21}$ in one forward pass, outputting mean trajectories $\mu$ and total predictive variance $\sigma^2$ (denoted $\hat{\sigma}^2$ in Fig.~\ref{fig:mppi_coupling}). Denormalized $\mu$ drives parallel 22-step soft-sensor rollouts (without mutating live sensor states or accessing ground truth) to evaluate $J_{\mathrm{quality}}$, while $\sigma^2$ enters $J_{\mathrm{base}}$ to down-weight out-of-distribution (OOD) high-disagreement trajectories.
  \item \textbf{Synergy of physical monotonicity and ESS bisection:} Because MPPI relies purely on trajectory cost rankings, counterfactual difference supervision and monotonicity regularization ensure directional fidelity (``more fuel $\to$ higher predicted gas temperature $\to$ higher estimated core temperature''), while 30-step ESS bisection stabilizes $\mathrm{softmax}(-J/\lambda)$ against sharp scale shifts induced by squared-hinge penalties.
  \item \textbf{Receding-horizon execution and shifted warm-start:} After 6 iterations, only the first action $\mathbf{a}_0^* \in \mathbb{R}^{21}$ is applied to the kiln twin, and the converged knot vector $\theta$ is shifted forward by one step into the warm-start buffer $\theta_{\mathrm{warm}}$ for the next control cycle.
\end{enumerate}

\FloatBarrier
\section{Simulation Experiments and Results}
\label{sec:exp}

\subsection{Simulation Setup, Controller Baselines, and Evaluation Metrics}
\label{sec:setup}

Each closed-loop episode runs for 700 steps ($\Delta t = 10\,\mathrm{s}$): steps 0--499 allow full thermal stabilization from the initial operating point to the high-temperature firing reference ($sp_{\mathrm{hot,FIRE}} = 1302.39\,\mathrm{K}$), and steps 500--699 (200 steps, $\approx 33.3\,\mathrm{min}$) form the fixed evaluation window \texttt{EVAL}. All multi-arm comparisons use paired common random numbers (CRN) under identical seeds; decision criteria for exploratory studies were pre-registered prior to execution and cross-verified by independent recalculation scripts. The closed-loop operating point is $u_0 = 0.25$ with soft-sensor static offset $\mathrm{bias}_K = +20\,\mathrm{K}$.

The closed-loop evaluations involve the following controller configurations:
\begin{itemize}
  \item \textbf{Gas-PID (conventional zone-wise gas PID):} A 20-zone gain-scheduled PID controller with adjacent-zone feedforward decoupling that tracks fixed furnace gas setpoints $sp$ without a soft-sensor outer loop, representing standard industrial kiln control.
  \item \textbf{SS-PID (soft-sensor cascade PID):} Augments Gas-PID with a soft-sensor outer loop that applies proportional adjustments to firing-zone gas setpoints based on estimated core-temperature deviation and gradient exceedance ($k_{\mathrm{outer}} = 0.30$, $k_{\mathrm{gap}} = 0.10$, clipped to $\pm 60\,\mathrm{K}$), forming an equal-information PID baseline.
  \item \textbf{LQ-MPC (multivariable linear-quadratic baseline):} A multivariable linear-quadratic controller built upon an offline-identified 20-zone discrete LTI gas model $T_{k+1} = A T_k + B u_k + b$ and firing-zone process sensitivities ($\partial T_c / \partial T_{\mathrm{gas}} = 0.8633$, $\partial\mathrm{gap}/\partial T_{\mathrm{gas}} = 0.1167$), inverting equivalent firing-zone gas targets from the same soft-sensor estimates $(\hat{T}_c, \hat{g})$ and solving finite-horizon LQ control ($H = 30$, $\lambda_u = 0.02$).
  \item \textbf{WM-MPPI preheating-weight variants:} The proposed world-model grouped MPPI controller varying only $w_{\mathrm{pre,max}} \in \{0,\ 0.5,\ 1.0\}$, where $w_{\mathrm{pre,max}} = 0$ is the unpenalized control and $w_{\mathrm{pre,max}} = 1.0$ is the heavy-penalty reference.
  \item \textbf{WM-MPPI ($w_{\mathrm{pre,max}} = 0.5$, proposed main configuration):} The selected moderate-penalty configuration with $w_{\mathrm{pre,max}} = 0.5$.
\end{itemize}
For the large-sample four-arm benchmark on $n = 10$ fresh independent seeds (3001--3010), statistical significance of WM-MPPI against each baseline is assessed via two-sided Wilcoxon signed-rank tests~\cite{wilcoxon1945individual} with Holm--Bonferroni multiple-comparison correction~\cite{holm1979simple} applied per metric across the $m = 3$ baseline comparisons (we also verify robustness under a joint $m = 6$ family combining the two primary process metrics), complemented by paired bootstrap 95\% confidence intervals ($B = 10{,}000$ resamples)~\cite{efron1994introduction} and standardized paired effect sizes (Cohen's $d_z$).

Offline evaluation over \texttt{EVAL} (steps 500--699) uses ground-truth states disconnected from the control loop:
\begin{itemize}
  \item \textbf{Core-window occupancy $\mathrm{tc\_win\_frac}$:} Fraction of \texttt{EVAL} steps where $tc_{\star}$ lies within $[1237.94,\, 1267.94]\,\mathrm{K}$. An inner \textbf{core-margin band} with inward margin $\delta_{\mathrm{in}} = 3\,\mathrm{K}$, i.e., $[1240.94,\, 1264.94]\,\mathrm{K}$, is also tracked (belly fraction).
  \item \textbf{Under-firing and over-firing:} Total and longest consecutive \texttt{EVAL} steps with $tc_{\star} < 1237.94\,\mathrm{K}$ (a consecutive run $\ge 5$ steps is defined as systematic under-firing); over-firing is measured by $\mathrm{max\_over} = \max_{k\in\mathrm{EVAL}}[tc_{\star,k} - t_{\mathrm{hi}}]_+$ and its mean $\mathrm{over\_mean}$.
  \item \textbf{Thermal-gradient exceedance integral $\mathrm{gap44}$ ($\mathrm{K\cdot min}$):} Computed by applying a 15-step ($150\,\mathrm{s}$) moving average $\tilde{g}_k = \frac{1}{15}\sum_{j=-7}^{7}\mathrm{gap}_{\star,k+j}$ to the true gradient sequence and integrating exceedances above $44\,\mathrm{K}$ over \texttt{EVAL}:
  \begin{equation}
    \mathrm{gap44} = \sum_{k=500}^{699} [\tilde{g}_k - 44]_+ \cdot \frac{\Delta t}{60}.
    \label{eq:gap44}
  \end{equation}
  \item \textbf{Soft-sensor diagnostics:} Mean estimation bias $\overline{\hat{t}_c - tc_{\star}}$ and Pearson correlation $r(\hat{t}_c, tc_{\star})$ over \texttt{EVAL}, reported strictly as diagnostics.
  \item \textbf{Furnace-gas hard constraints:} Firing-zone excursion duration $\mathrm{gas\_f} \le 1.0\,\mathrm{min}$ ($|T - sp| > 10\,\mathrm{K}$) and preheating-zone excursion duration $\mathrm{gas\_p} \le 1.0\,\mathrm{min}$ (single-zone $|T - sp| > 15\,\mathrm{K}$).
  \item \textbf{Actuation and energy hard constraints:} Mean absolute action step change $du \le 0.207$ (averaged over 21 channels) and normalized mean energy $E \le 1.4795$ (mean of $u+1$ over 20 zones). Satisfying all four hard constraints is denoted ``4/4''; any exceedance is denoted ``Violation.''
\end{itemize}
All process windows and hard thresholds are research benchmark settings rather than plant operating standards. Note that the preheating soft-penalty deadband ($8\,\mathrm{K}$) differs from the hard-constraint threshold ($15\,\mathrm{K}$); $\mathrm{gas\_p} = 0$ indicates zero violations under the $15\,\mathrm{K}$ hard threshold. Tables~\ref{tab:params} and~\ref{tab:params2} summarize all system, model, controller, and experimental parameters.

\begin{table}[!htbp]
\centering
\caption{Summary of kiln physics twin, world model, grouped MPPI, and evaluation parameters}
\label{tab:params}
\small
\begin{tabularx}{\textwidth}{@{}l l Y@{}}
\toprule
\textbf{Category} & \textbf{Parameter} & \textbf{Value / Setting} \\
\midrule
\multirow{3}{*}{Physics twin}
 & Geometry \& step & $N = 20$ zones, $\ell_{\mathrm{zone}} = 3.0\,\mathrm{m}$ ($60\,\mathrm{m}$ total), $\Delta t = 10\,\mathrm{s}$ \\
 & True slab heat transfer & $\varepsilon = 0.85$, $k_{\mathrm{cond}} = 1.5\,\mathrm{W/(m\cdot K)}$, $h_{\mathrm{conv}} = 25.0\,\mathrm{W/(m^2\cdot K)}$ \\
 & Speed \& sections & $v_{\mathrm{base}} = 0.02\,\mathrm{m/s}$; \texttt{PRE}: zones 6--9; \texttt{FIRE}: zones 10--14 \\
\midrule
\multirow{4}{*}{World model}
 & Backbone & 4-layer Pre-LN Transformer, $d_{\mathrm{model}} = 128$, 8 heads ($d_{\mathrm{head}}=16$), $2\times$ FFN, shared $B_{\mathrm{phys}}$ ($640\times 640$) \\
 & Multi-scale horizon & $L_{\mathrm{hist}} = 10$ (200 tokens), $h_{\mathrm{raw}} = 80$ ($800\,\mathrm{s}$), $10\times 10\,\mathrm{s} + 11\times 60\,\mathrm{s} + 40\,\mathrm{s}$ ($L_{\mathrm{fut}} = 22$, 440 tokens) \\
 & Multi-head uncertainty & 3 heads ($128\to 64\to 2$), seeds $(17, 101, 20260707)$, leaky kernel ($\tau_0 = 1972\,\mathrm{s}$) \\
 & Size \& checkpoint & 617{,}417 trainable params (4.14\,MB), \texttt{ckpt\_v13\_steady.pt.phase1.pt} \\
\midrule
\multirow{3}{*}{Grouped MPPI}
 & Action parameterization & 6 zone groups $\times$ 4 knots $+$ 4 speed knots $= 28$ dims ($dv \equiv 0$ in closed loop) \\
 & Sampling \& temperature & $K = 256$, $n_{\mathrm{iter}} = 6$, $\beta = 0.7$, $\sigma: 0.15 \to 0.03$, target ESS $\approx 16$ \\
 & Cost weights & $w_{\mathrm{win}}=1$, $w_{\mathrm{hi}}=8$, $w_{\mathrm{mid}}=4$, $w_{\mathrm{gap}}=1$, $w_{\mathrm{gas}}=4$, $\varepsilon_{\mathrm{gas}}=8\,\mathrm{K}$, $w_{\mathrm{pre,max}} \in \{0,\ 0.5,\ 1.0\}$ \\
\midrule
\multirow{4}{*}{Evaluation metrics}
 & Firing window \& margin & \texttt{EVAL} (steps 500--699): $tc_{\star} \in [1237.94,\, 1267.94]\,\mathrm{K}$; inner margin $\delta_{\mathrm{in}} = 3\,\mathrm{K}$ \\
 & Gas hard constraints & $\mathrm{gas\_f} \le 1.0\,\mathrm{min}$ ($|\Delta T| > 10\,\mathrm{K}$); $\mathrm{gas\_p} \le 1.0\,\mathrm{min}$ ($|\Delta T| > 15\,\mathrm{K}$) \\
 & Actuation \& energy & $du \le 0.207$ (21-ch mean $|\Delta a|$); $E \le 1.4795$ (20-zone mean $u+1$) \\
 & Under-fire \& gradient & Systematic under-fire: $tc_{\star} < 1237.94\,\mathrm{K}$ for $\ge 5$ consecutive steps; $\mathrm{gap44}$ in $\mathrm{K\cdot min}$ \\
\bottomrule
\end{tabularx}
\end{table}

\begin{table}[!htbp]
\centering
\caption{Supplementary parameters: physics twin, soft sensor, actuator dynamics, and experimental suites}
\label{tab:params2}
\small
\begin{tabularx}{\textwidth}{@{}l l Y@{}}
\toprule
\textbf{Category} & \textbf{Parameter} & \textbf{Value / Setting} \\
\midrule
\multirow{6}{*}{Physics twin}
 & Capacity \& power & $C_{\mathrm{zone},i} = 2.0\times 10^6(1+0.3\sin\pi f_i)\,\mathrm{J/K}$, $P_{\max,i} = 360\times 10^3(0.6+0.8\sin\pi f_i)\,\mathrm{W}$ \\
 & Loss \& conduction & Wall loss $k_{\mathrm{loss},i} = 180(1+0.4 f_i)\,\mathrm{W/K}$ ($T_{\mathrm{amb}}=298\,\mathrm{K}$); $k_{\mathrm{adj}} = 750\,\mathrm{W/K}$ \\
 & Slab properties & $\rho = 2400\,\mathrm{kg/m^3}$, $c_p = 900\,\mathrm{J/(kg\cdot K)}$, $\delta = 0.012\,\mathrm{m}$; spacing $1.5\,\mathrm{m}$, $k_{\mathrm{mat}} = 360\,\mathrm{W/K}$ \\
 & Radiation \& flue gas & $\varepsilon_{\mathrm{zone}} = 0.75$, $A_{\mathrm{rad}} = 2.0\,\mathrm{m^2}$ (4 sub-steps); $k_{\mathrm{flue}} = 540\,\mathrm{W/K}$ \\
 & Speed \& actuator & $v = v_{\mathrm{base}}(1 + 0.3\,dv)$; lag $\tau_{\mathrm{act}} = 20\,\mathrm{s}$, deadband $0.03$, slew limit $0.06$/step \\
 & Sections & Entry 0--5; Preheating 6--9; Firing 10--14; Cooling 15--19 \\
\midrule
\multirow{2}{*}{Soft sensor}
 & Two-node Eulerian model & $\varepsilon = 0.72$, $k_{\mathrm{cond}} = 1.15\,\mathrm{W/(m\cdot K)}$, $h_{\mathrm{conv}} = 19.0\,\mathrm{W/(m^2\cdot K)}$ \\
 & Smoothing \& offset & EMA coefficient $\alpha_{\mathrm{ema}} = 0.35$; static offset $\mathrm{bias}_K = 20\,\mathrm{K}$ \\
\midrule
\multirow{3}{*}{Objective}
 & Center \& gradient thr. & $t_{\mathrm{mid}} = 1252.94\,\mathrm{K}$; gradient threshold $44\,\mathrm{K}$ \\
 & Base cost weights & $w_{\mathrm{smooth}} = 0.2$, $w_{du} = 1.0$, $w_{\mathrm{trust}} = 0.02$, $\gamma_{\mathrm{unc}} = 0.5$, $w_{\mathrm{track}} = 0$ \\
 & Gas penalty reduction & Mean over all 20 zones (\texttt{gas\_reduce} $=$ \texttt{mean}) \\
\midrule
\multirow{5}{*}{Experimental suites}
 & Episode \& window & 700 steps; warm-up 0--499; \texttt{EVAL} 500--699; $sp_{\mathrm{hot,FIRE}} = 1302.39\,\mathrm{K}$ \\
 & Initial condition & $u_0 = 0.25$, $\mathrm{bias}_K = +20\,\mathrm{K}$; same-seed CRN pairing \\
 & Preheating weight study & $w_{\mathrm{hi}}=8$, $w_{\mathrm{mid}}=4$, $\varepsilon_{\mathrm{gas}}=8\,\mathrm{K}$, $G=6$/28D, $dv\equiv 0$, $K=256$; seeds 2801--2803 \\
 & Joint test / Calibration & Joint: WM-MPPI vs.\ LQ-MPC, seeds 2201--2203; Bias calibration: S0 ($c=0$) vs.\ S1 ($c=15.4\,\mathrm{K}$), seeds 2901--2903 \\
 & Large-sample ($n=10$) & Gas-PID, SS-PID, LQ-MPC, WM-MPPI with CRN, fresh seeds 3001--3010 (smoke seed 3000) \\
\bottomrule
\end{tabularx}
\end{table}

\FloatBarrier
\subsection{Open-Loop World Model Forecasting Evaluation}
\label{sec:openloop}

\begin{figure}[!htbp]
  \centering
  \includegraphics[width=\textwidth]{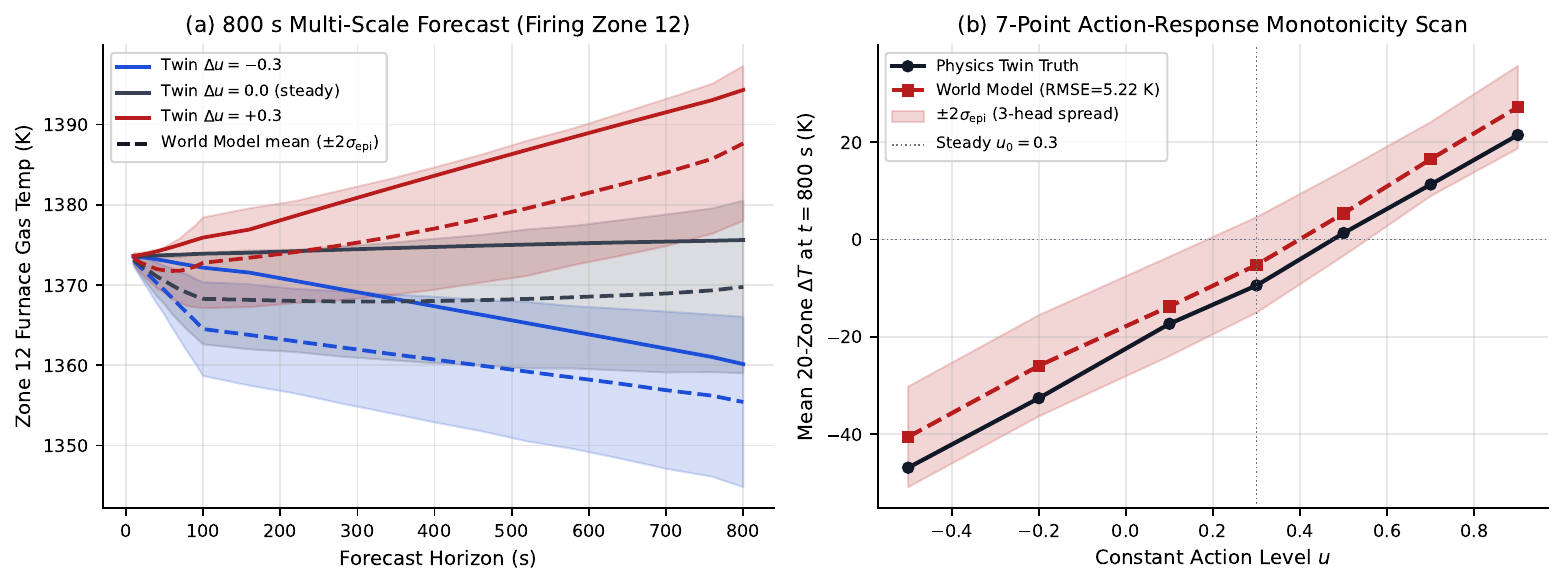}
  \caption{Open-loop evaluation of the world model against \texttt{RollerKilnSimulator}. (a)~800\,s multi-scale gas temperature forecasts in firing zone 12 under step perturbations $\Delta u \in \{-0.3, 0.0, +0.3\}$; (b)~7-point action-response monotonicity scan over $u \in [-0.5, 0.9]$ (20-zone mean $\Delta T$ at $t=800\,\mathrm{s}$, RMSE $= 5.22\,\mathrm{K}$). Shaded bands denote $\pm 2\sigma_{\mathrm{epi}}$ across the three bootstrap heads.}
  \label{fig:forecast}
\end{figure}

Fig.~\ref{fig:forecast} evaluates the released world-model checkpoint on the kiln physics twin at a steady operating point ($u_0 = 0.3$, slightly above the closed-loop baseline $u_0 = 0.25$). Over the $800\,\mathrm{s}$ multi-scale horizon in firing zone 12 (Fig.~\ref{fig:forecast}a), the model accurately tracks both positive and negative burner step perturbations ($\Delta u \in \{-0.3, 0.0, +0.3\}$). Across a 7-point uniform action scan ($u \in [-0.5, 0.9]$, Fig.~\ref{fig:forecast}b), the predicted 20-zone mean terminal temperature rise at $t = 800\,\mathrm{s}$ is strictly monotonic with burner power, achieving an RMSE of $5.22\,\mathrm{K}$ against the mechanistic twin. Because the Phase~1 checkpoint precedes Phase~2 NLL calibration, shaded bands show epistemic spread ($\pm 2\sigma_{\mathrm{epi}}$) across the three bootstrap heads rather than uncalibrated aleatoric variance.

\subsection{Preheating Penalty Weight Study}
\label{sec:p2}

\begin{figure}[!htbp]
  \centering
  \includegraphics[width=\textwidth]{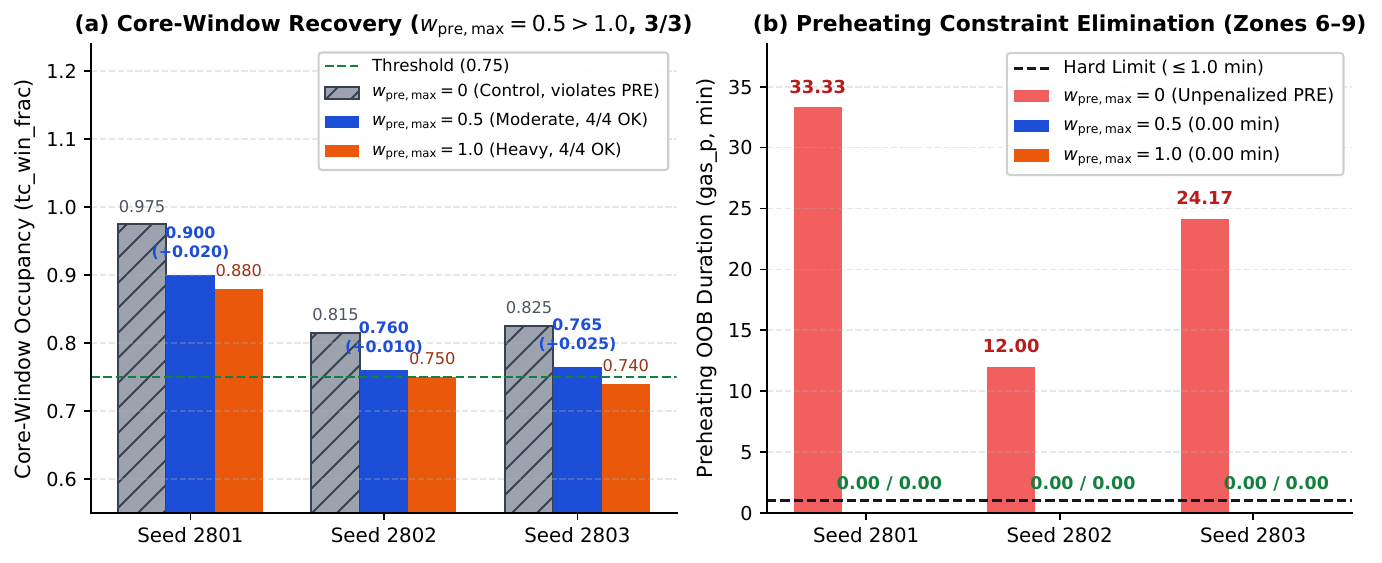}
  \caption{Paired preheating penalty weight comparison (seeds 2801--2803, $K = 256$, \texttt{EVAL} 500--699). (a)~$w_{\mathrm{pre,max}} = 0.5$ outperforms $1.0$ on 3/3 seeds with $\mathrm{tc\_win\_frac} \ge 0.75$; (b)~both $0.5$ and $1.0$ eliminate preheating hard-constraint violations ($0.00\,\mathrm{min}$ vs.\ 33.33 / 12.00 / 24.17\,min at $w_{\mathrm{pre,max}} = 0$).}
  \label{fig:p2}
\end{figure}

\begin{figure}[!htbp]
  \centering
  \includegraphics[width=0.92\textwidth]{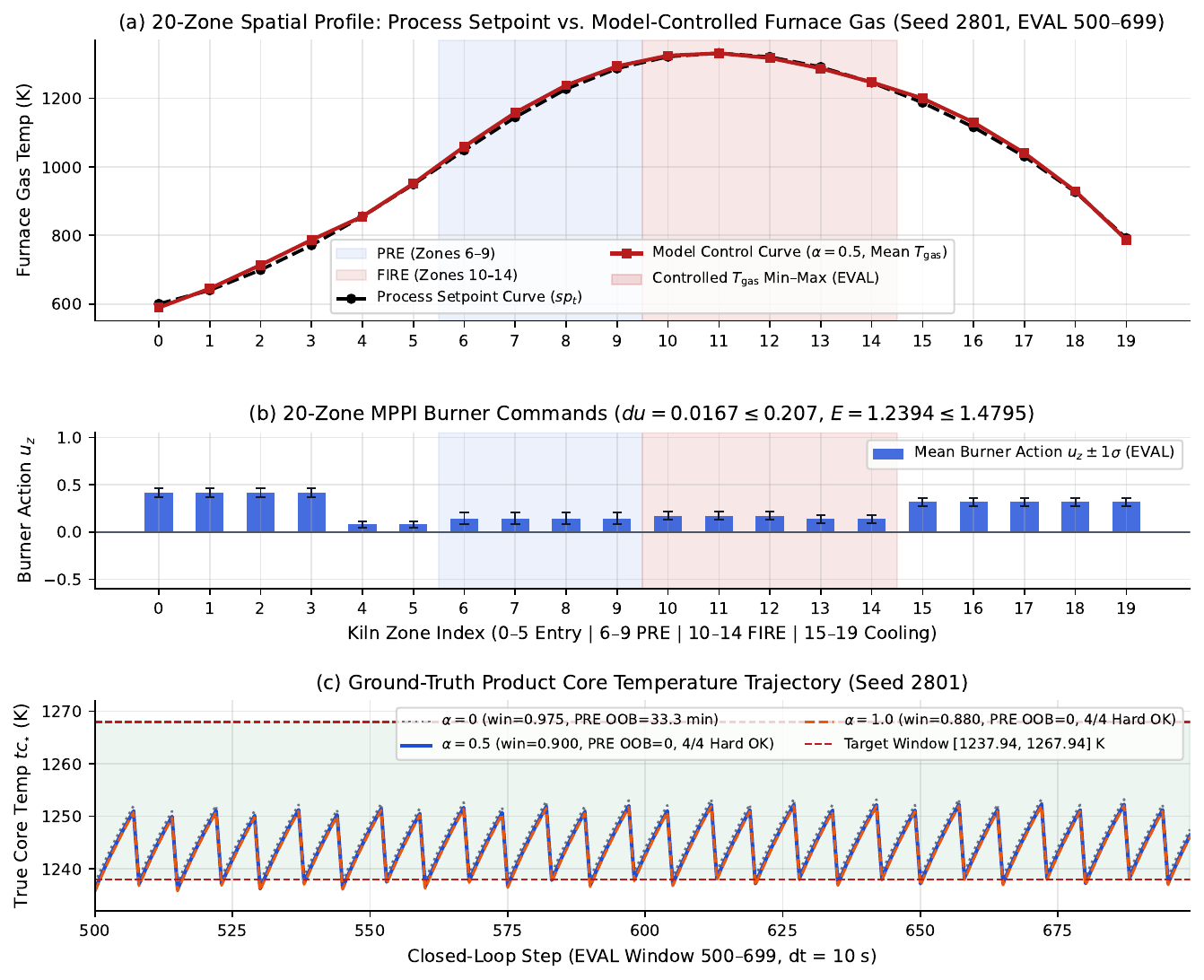}
  \caption{Closed-loop spatial and temporal profiles for seed 2801 (\texttt{EVAL} 500--699, $w_{\mathrm{pre,max}} = 0.5$; $\alpha$ denotes $w_{\mathrm{pre,max}}$). (a)~20-zone gas temperature profile vs.\ setpoint curve $sp_t$; (b)~mean $\pm 1\sigma$ MPPI burner commands ($du = 0.0167$, $E = 1.2394$); (c)~ground-truth slab core temperature $tc_{\star}$ vs.\ target window $[1237.94,\, 1267.94]\,\mathrm{K}$ (the $\approx 75\,\mathrm{s}$ sawtooth reflects discrete slab transport).}
  \label{fig:profile}
\end{figure}

This experiment varies only the preheating bilateral penalty weight $w_{\mathrm{pre,max}} \in \{0,\ 0.5,\ 1.0\}$ under same-seed CRN pairing across seeds 2801--2803 ($K = 256$, $dv \equiv 0$, \texttt{EVAL} 500--699). Table~\ref{tab:p2} reports per-seed outcomes; paired occupancy and preheating violation comparisons are shown in Fig.~\ref{fig:p2}, and spatial--temporal profiles for seed 2801 at $w_{\mathrm{pre,max}} = 0.5$ appear in Fig.~\ref{fig:profile}.

\begin{table}[!htbp]
\centering
\caption{Three-arm preheating penalty weight comparison (seeds 2801--2803). Bold rows highlight $w_{\mathrm{pre,max}} = 0.5$}
\label{tab:p2}
\small
\setlength{\tabcolsep}{4.5pt}
\resizebox{\textwidth}{!}{%
\begin{tabular}{@{}clccccccc@{}}
\toprule
\textbf{Seed} & \textbf{Configuration ($w_{\mathrm{pre,max}}$)} & $\mathrm{tc\_win\_frac}$ & $\overline{tc}_{\star}$ (K) & Under-fire / max run & $\mathrm{gas\_p}$ (min) & $\mathrm{gas\_f}$ (min) & Hard & Energy $E$ \\
\midrule
\multirow{3}{*}{2801} & $w_{\mathrm{pre,max}} = 0.0$ (control) & 0.975 & 1245.665 & 5 / 1 & 33.33 & 0.00 & Violation & 1.2382 \\
 & \textbf{$w_{\mathrm{pre,max}} = 0.5$ (main)} & \textbf{0.900} & \textbf{1244.540} & \textbf{20 / 1} & \textbf{0.00} & \textbf{0.00} & \textbf{4/4} & \textbf{1.2394} \\
 & $w_{\mathrm{pre,max}} = 1.0$ (heavy) & 0.880 & 1244.253 & 24 / 1 & 0.00 & 0.00 & 4/4 & 1.2396 \\
\midrule
\multirow{3}{*}{2802} & $w_{\mathrm{pre,max}} = 0.0$ (control) & 0.815 & 1242.852 & 37 / 2 & 12.00 & 0.00 & Violation & 1.4295 \\
 & \textbf{$w_{\mathrm{pre,max}} = 0.5$ (main)} & \textbf{0.760} & \textbf{1242.062} & \textbf{48 / 2} & \textbf{0.00} & \textbf{0.00} & \textbf{4/4} & \textbf{1.4291} \\
 & $w_{\mathrm{pre,max}} = 1.0$ (heavy) & 0.750 & 1241.812 & 50 / 2 & 0.00 & 0.00 & 4/4 & 1.4293 \\
\midrule
\multirow{3}{*}{2803} & $w_{\mathrm{pre,max}} = 0.0$ (control) & 0.825 & 1243.058 & 35 / 2 & 24.17 & 0.00 & Violation & 1.4133 \\
 & \textbf{$w_{\mathrm{pre,max}} = 0.5$ (main)} & \textbf{0.765} & \textbf{1242.264} & \textbf{47 / 2} & \textbf{0.00} & \textbf{0.00} & \textbf{4/4} & \textbf{1.4128} \\
 & $w_{\mathrm{pre,max}} = 1.0$ (heavy) & 0.740 & 1242.015 & 52 / 2 & 0.00 & 0.00 & 4/4 & 1.4129 \\
\bottomrule
\end{tabular}}
\end{table}

\noindent\textbf{Pre-registered outcome: Satisfies the dosage comparison criterion} (verified to zero discrepancy by independent recalculation). This verdict establishes only that $w_{\mathrm{pre,max}} = 0.5$ partially recovers core-window occupancy relative to $w_{\mathrm{pre,max}} = 1.0$ while maintaining all hard constraints; it does not imply full process qualification or plant readiness. Key observations:
\begin{enumerate}
  \item At $w_{\mathrm{pre,max}} = 0.5$, core-window occupancy reaches 0.900 / 0.760 / 0.765 (all $\ge 0.75$), consistently exceeding $w_{\mathrm{pre,max}} = 1.0$ by $+0.020$ / $+0.010$ / $+0.025$ across all three seeds.
  \item Both $w_{\mathrm{pre,max}} = 0.5$ and $1.0$ achieve $0.00\,\mathrm{min}$ for $\mathrm{gas\_p}$ and $\mathrm{gas\_f}$ (4/4 hard constraints satisfied), whereas $w_{\mathrm{pre,max}} = 0$ suffers severe preheating violations of 33.33 / 12.00 / 24.17\,min.
  \item At $w_{\mathrm{pre,max}} = 0.5$, longest consecutive under-firing runs are 1 / 2 / 2 steps ($< 5$), $\mathrm{max\_over} = 0$ across all arms, $du \in [0.0167, 0.0194]$ ($\le 0.207$), and $E \in [1.2394, 1.4291]$ ($\le 1.4795$). However, peak zone-wise preheating deviations reach 14.08 / 13.81 / 13.61\,K, leaving only 0.9--1.4\,K margin below the 15\,K hard limit.
  \item As seen in Fig.~\ref{fig:profile}c, $tc_{\star}$ exhibits a regular sawtooth oscillation of period 7--8 steps (70--80\,s), arising physically from discrete Lagrangian slabs spaced at $1.5\,\mathrm{m}$ entering and exiting the firing-zone averaging window at $v_{\mathrm{base}} = 0.02\,\mathrm{m/s}$ ($1.5/0.02 = 75\,\mathrm{s}$). When mean core temperature sits near the lower bound, sawtooth troughs briefly dip below $1237.94\,\mathrm{K}$, explaining why cumulative under-firing counts (20--48 steps) coexist with short maximum runs (1--2 steps).
  \item Relative to the unpenalized control ($w_{\mathrm{pre,max}} = 0$), $w_{\mathrm{pre,max}} = 0.5$ still incurs lower occupancy (0.975 $\to$ 0.900, 0.815 $\to$ 0.760, 0.825 $\to$ 0.765) and more under-firing steps; recovery is strictly relative to $w_{\mathrm{pre,max}} = 1.0$. Soft-sensor mean bias $\overline{\hat{t}_c - tc_{\star}}$ is small ($+0.04$ / $+0.32$ / $+0.28\,\mathrm{K}$), whereas raw step-wise correlation is near zero ($r(\hat{t}_c, tc_{\star}) = 0.116$ / $0.031$ / $-0.019$). Variance decomposition confirms that $98.4\%$--$99.4\%$ of the raw $tc_{\star}$ variance ($\mathrm{std} = 4.59$--$4.66\,\mathrm{K}$) arises from the uncontrollable $75\,\mathrm{s}$ discrete-slab transport sawtooth noted in item~4; removing this sawtooth via a 15-step (two-period) edge-normalized centered moving average yields a slow thermal component ($\mathrm{std} = 0.17$--$0.46\,\mathrm{K}$, comparable to $\mathrm{std}(\hat{t}_c) = 0.50$--$0.66\,\mathrm{K}$) with markedly stronger correlation $r_{\mathrm{slow}} = +0.655$ / $+0.617$ / $+0.192$ (the lower value on seed 2803 reflects its nearly flat slow drift, $\mathrm{std} = 0.17\,\mathrm{K}$). Because this study includes no sensing-ablation control arm, we nonetheless refrain from attributing closed-loop gains to sensing improvement.
\end{enumerate}

\FloatBarrier
\subsection{Exploratory Joint Comparison Against Multivariable LQ-MPC}
\label{sec:joint}

An initial CRN-paired joint comparison on seeds 2201--2203 evaluates WM-MPPI ($w_{\mathrm{pre,max}} = 0.5$) against LQ-MPC (Table~\ref{tab:joint}).

\begin{table}[!htbp]
\centering
\caption{Exploratory joint comparison between WM-MPPI ($w_{\mathrm{pre,max}}=0.5$) and LQ-MPC (seeds 2201--2203, \texttt{EVAL} 500--699)}
\label{tab:joint}
\small
\setlength{\tabcolsep}{4.5pt}
\resizebox{\textwidth}{!}{%
\begin{tabular}{@{}ccccccccccc@{}}
\toprule
\textbf{Seed} & \textbf{\shortstack{LQ\\$\mathrm{gap44}$}} & \textbf{\shortstack{WM\\$\mathrm{gap44}$}} & \textbf{\shortstack{WM\\Belly}} & \textbf{\shortstack{WM\\$\overline{tc}_{\star}$ (K)}} & \textbf{\shortstack{LQ\\Win}} & \textbf{\shortstack{WM\\Win}} & \textbf{\shortstack{WM Under\\steps / max}} & \textbf{\shortstack{WM\\$E$}} & \textbf{\shortstack{WM\\Hard}} & \textbf{\shortstack{LQ\\Hard}} \\
\midrule
2201 & 30.6281 & 0.0000 & 0.560 & 1241.595 & 0.655 & 0.720 & 56 / 3 & 1.4379 & 4/4 & 4/4 \\
2202 & 20.1200 & 0.0000 & 0.730 & 1244.660 & 0.785 & 0.905 & 19 / 1 & 1.2476 & 4/4 & 4/4 \\
2203 & 25.4982 & 0.0000 & 0.480 & 1240.352 & 0.615 & 0.650 & 70 / 3 & \textbf{1.5070} & \textbf{Violation} & \textbf{Violation ($E=1.5221$)} \\
\bottomrule
\end{tabular}}

\vspace{0.3em}
\parbox{\textwidth}{\raggedright\footnotesize Note: WM denotes WM-MPPI ($w_{\mathrm{pre,max}} = 0.5$), LQ denotes LQ-MPC; $\mathrm{gap44}$ is in $\mathrm{K\cdot min}$.}
\end{table}

\noindent\textbf{Pre-registered outcome: Both the incremental gate and the qualification gate FAIL} (evaluated independently):
\begin{itemize}
  \item \textbf{Incremental gate} ($\mathrm{gap44}_{\mathrm{WM}} \le 0.1 \times \mathrm{gap44}_{\mathrm{LQ}}$ with baseline hard constraints satisfied): 2/3 seeds pass, failing the 3/3 threshold because LQ-MPC violates the energy cap on seed 2203 and is counted as a failure under the pre-registered rule.
  \item \textbf{Qualification gate} (belly fraction $\ge P_{\mathrm{in}} = 0.45$, $\mathrm{gap44}_{\mathrm{WM}} \le G_{\mathrm{gap}} = 1.0\,\mathrm{K\cdot min}$, and 4/4 hard constraints): both primary sub-metrics pass on 3/3 seeds (belly fraction 0.560 / 0.730 / 0.480; $\mathrm{gap44}_{\mathrm{WM}} = 0.0000\,\mathrm{K\cdot min}$), but WM-MPPI exceeds the energy cap on seed 2203 ($E = 1.5070 > 1.4795$), causing gate failure.
\end{itemize}
Across all six runs, $\mathrm{gas\_f} = \mathrm{gas\_p} = 0.00\,\mathrm{min}$ and $du \in [0.0042, 0.0200]$ ($\le 0.207$), while $\mathrm{max\_over} = \mathrm{over\_mean} = 0$ and WM-MPPI longest under-firing runs remain $< 5$ (3 / 1 / 3 steps). Notably, both controllers breach the energy cap on seed 2203 ($E = 1.5221$ for LQ-MPC vs.\ $1.5070$ for WM-MPPI), pointing to an exogenous calorific-drift effect rather than a controller-specific defect. Because this exploratory check lacks PID baselines and uses only $n = 3$, no statistical claim is drawn from it alone; Section~\ref{sec:n10} provides full four-arm statistical validation on $n = 10$ fresh seeds.

\FloatBarrier
\subsection{Large-Sample Four-Arm Closed-Loop Benchmark and Statistical Testing (\texorpdfstring{$n = 10$}{n = 10})}
\label{sec:n10}

\begin{figure}[!htbp]
  \centering
  \includegraphics[width=\textwidth]{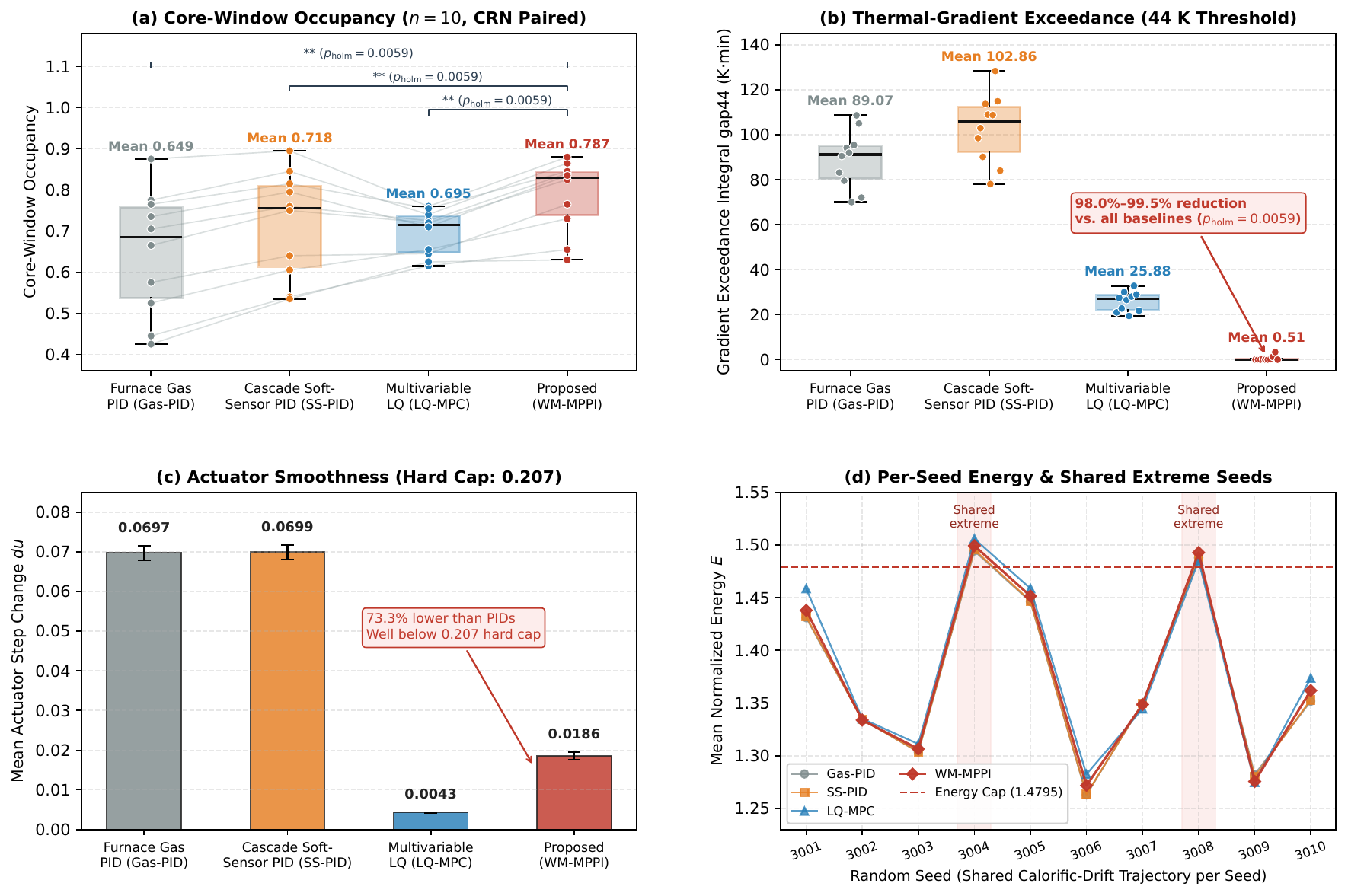}
  \caption{Four-arm closed-loop statistical benchmark over $n = 10$ independent seeds (3001--3010). (a)~Core-window occupancy boxplots with CRN paired trajectories; (b)~thermal-gradient exceedance integral $\mathrm{gap44}$; (c)~mean actuator step change $du$; (d)~per-seed mean energy $E$, with shaded bars marking seeds 3004 and 3008 where exogenous low-calorific drift causes all four arms to exceed the energy threshold simultaneously.}
  \label{fig:n10}
\end{figure}

To resolve the small sample size and missing PID baselines of the exploratory check, we conduct a full CRN-paired four-arm benchmark comparing Gas-PID, SS-PID, LQ-MPC, and WM-MPPI ($w_{\mathrm{pre,max}} = 0.5$) across $n = 10$ fresh, untouched independent seeds (3001--3010; smoke test on separate seed 3000 excluded from statistics) under identical operating conditions ($dv \equiv 0$, \texttt{EVAL} 500--699). Table~\ref{tab:n10_summary} reports mean $\pm$ standard deviation and hard-constraint pass rates, Table~\ref{tab:n10_wilcoxon} details the paired statistical tests, and Fig.~\ref{fig:n10} visualizes distributions, paired seed trajectories, and energy profiles.

\begin{table}[!htbp]
\centering
\caption{Large-sample four-arm closed-loop performance summary (independent seeds 3001--3010, $n = 10$, \texttt{EVAL} 500--699, Mean $\pm$ SD)}
\label{tab:n10_summary}
\small
\setlength{\tabcolsep}{4pt}
\resizebox{\textwidth}{!}{%
\begin{tabular}{@{}lcccccccc@{}}
\toprule
\textbf{Controller} & \textbf{Win Frac.} & \textbf{Belly Frac.} & \textbf{Under (steps / max)} & \textbf{$\mathrm{gap44}$ (K$\cdot$min)} & \textbf{Gas OOB F/P (min)} & \textbf{Step $du$} & \textbf{Energy $E$} & \textbf{Hard 4/4} \\
\midrule
Gas-PID & $0.649 \pm 0.150$ & $0.475 \pm 0.158$ & $70.2 \pm 30.1$ / $3.4$ (max 5) & $89.07 \pm 12.87$ & $0.00$ / $0.00$ & $0.0697 \pm 0.0018$ & $1.3744 \pm 0.0845$ & 8/10 \\
SS-PID  & $0.718 \pm 0.129$ & $0.553 \pm 0.131$ & $56.4 \pm 25.8$ / $2.8$ (max 4) & $102.86 \pm 15.40$ & $0.00$ / $0.00$ & $0.0699 \pm 0.0018$ & $1.3747 \pm 0.0849$ & 8/10 \\
LQ-MPC  & $0.695 \pm 0.055$ & $0.529 \pm 0.059$ & $61.0 \pm 11.0$ / $2.8$ (max 3) & $25.88 \pm 4.40$ & $0.00$ / $0.00$ & $\mathbf{0.0043 \pm 0.0001}$ & $1.3830 \pm 0.0868$ & 8/10 \\
\textbf{WM-MPPI} & $\mathbf{0.787 \pm 0.088}$ & $\mathbf{0.613 \pm 0.096}$ & $\mathbf{42.6 \pm 17.7}$ / $\mathbf{2.1}$ (\textbf{max 3}) & $\mathbf{0.51 \pm 1.07}$ & $\mathbf{0.00}$ / $\mathbf{0.00}$ & $0.0186 \pm 0.0010$ & $1.3780 \pm 0.0862$ & \textbf{8/10} \\
\bottomrule
\end{tabular}}

\vspace{0.3em}
\parbox{\textwidth}{\raggedright\footnotesize Note: Mean ground-truth core temperatures $\overline{tc}_{\star}$ are $1240.37 \pm 2.66\,\mathrm{K}$ (Gas-PID), $1241.68 \pm 2.32\,\mathrm{K}$ (SS-PID), $1241.14 \pm 0.96\,\mathrm{K}$ (LQ-MPC), and $1242.57 \pm 1.54\,\mathrm{K}$ (WM-MPPI). Over-firing is strictly zero ($\mathrm{max\_over} = 0.00\,\mathrm{K}$, $\mathrm{over\_mean} = 0.00\,\mathrm{K}$) across all 40 runs ($200\,\mathrm{tc\_win\_frac} + \mathrm{under\_steps} = 200$). All four arms fail hard constraints only on seeds 3004 and 3008 due to shared energy-cap exceedance.}
\end{table}

\begin{table}[!htbp]
\centering
\caption{CRN-paired statistical tests of WM-MPPI vs.\ each baseline ($n = 10$, two-sided Wilcoxon signed-rank test, per-metric Holm--Bonferroni correction with $m = 3$, paired bootstrap 95\% CI)}
\label{tab:n10_wilcoxon}
\small
\setlength{\tabcolsep}{4.5pt}
\resizebox{\textwidth}{!}{%
\begin{tabular}{@{}llccccc@{}}
\toprule
\textbf{Metric} & \textbf{Baseline} & \textbf{Paired Mean $\Delta$} & \textbf{Bootstrap 95\% CI} & \textbf{$p_{\mathrm{raw}}$} & \textbf{$p_{\mathrm{holm}}$} & \textbf{Cohen's $d_z$} \\
\midrule
\multirow{3}{*}{Core window $\mathrm{tc\_win\_frac}$}
 & Gas-PID & $\mathbf{+0.1380}$ & $[+0.0970,\ +0.1765]$ & 0.0020 & \textbf{0.0059} & $+2.02$ \\
 & SS-PID  & $\mathbf{+0.0690}$ & $[+0.0400,\ +0.0965]$ & 0.0039 & \textbf{0.0059} & $+1.43$ \\
 & LQ-MPC  & $\mathbf{+0.0920}$ & $[+0.0660,\ +0.1135]$ & 0.0020 & \textbf{0.0059} & $+2.25$ \\
\midrule
\multirow{3}{*}{Core-margin belly frac.}
 & Gas-PID & $\mathbf{+0.1380}$ & $[+0.1005,\ +0.1760]$ & 0.0020 & \textbf{0.0059} & $+2.13$ \\
 & SS-PID  & $\mathbf{+0.0595}$ & $[+0.0375,\ +0.0810]$ & 0.0039 & \textbf{0.0059} & $+1.60$ \\
 & LQ-MPC  & $\mathbf{+0.0840}$ & $[+0.0600,\ +0.1060]$ & 0.0020 & \textbf{0.0059} & $+2.12$ \\
\midrule
\multirow{3}{*}{Gradient $\mathrm{gap44}$ (K$\cdot$min)}
 & Gas-PID & $\mathbf{-88.56}$ & $[-95.62,\ -81.35]$ & 0.0020 & \textbf{0.0059} & $-7.25$ \\
 & SS-PID  & $\mathbf{-102.36}$ & $[-110.97,\ -93.54]$ & 0.0020 & \textbf{0.0059} & $-6.88$ \\
 & LQ-MPC  & $\mathbf{-25.38}$ & $[-27.69,\ -23.00]$ & 0.0020 & \textbf{0.0059} & $-6.36$ \\
\midrule
\multirow{3}{*}{Action step $du$}
 & Gas-PID & $\mathbf{-0.0511}$ & $[-0.0519,\ -0.0504]$ & 0.0020 & \textbf{0.0059} & $-38.60$ \\
 & SS-PID  & $\mathbf{-0.0513}$ & $[-0.0522,\ -0.0506]$ & 0.0020 & \textbf{0.0059} & $-36.89$ \\
 & LQ-MPC  & $+0.0143$ & $[+0.0137,\ +0.0149]$ & 0.0020 & \textbf{0.0059} & $+14.48$ \\
\midrule
\multirow{3}{*}{Mean energy $E$}
 & Gas-PID & $+0.0035$ & $[+0.0004,\ +0.0063]$ & 0.0840 & 0.1934 & $+0.69$ \\
 & SS-PID  & $+0.0033$ & $[+0.0007,\ +0.0057]$ & 0.0645 & 0.1934 & $+0.77$ \\
 & LQ-MPC  & $-0.0050$ & $[-0.0100,\ -0.0002]$ & 0.1055 & 0.1934 & $-0.61$ \\
\bottomrule
\end{tabular}}

\vspace{0.3em}
\parbox{\textwidth}{\raggedright\footnotesize Note: $p_{\mathrm{holm}}$ is adjusted within each metric's $m = 3$ baseline family ($0.001953 \times 3 = 0.0059$). Combining the two primary process metrics ($\mathrm{tc\_win\_frac}$ and $\mathrm{gap44}$) into a single $m = 6$ family preserves significance across all six comparisons ($p_{\mathrm{holm}} \le 0.0117$). For energy $E$, Holm-adjusted Wilcoxon tests do not reject the null of no difference ($p_{\mathrm{holm}} = 0.1934$), although bootstrap 95\% CIs exclude zero by a small margin ($|\Delta| \le 0.0051$, $<0.4\%$ of mean energy).}
\end{table}

The large-sample paired comparison reveals three clear statistical findings:
\begin{enumerate}
  \item \textbf{Structural limitations of classical baselines:} Gas-PID maintains $0.00\,\mathrm{min}$ gas violations but yields a mean core-window occupancy of only $0.649$ (minimum $0.425$) with severe gradient exceedance ($\mathrm{gap44} = 89.07\,\mathrm{K\cdot min}$). Adding the soft-sensor cascade outer loop (SS-PID) significantly increases occupancy to $0.718$ ($p = 0.0020$ vs.\ Gas-PID), yet the single-loop outer correction lacks multi-zone coordination and significantly worsens $\mathrm{gap44}$ to $102.86\,\mathrm{K\cdot min}$ ($p = 0.0020$). LQ-MPC lowers $\mathrm{gap44}$ to $25.88\,\mathrm{K\cdot min}$ with the smoothest actuation ($du = 0.0043$), but fails to achieve statistically significant occupancy gains over either Gas-PID or SS-PID ($p = 0.232$ and $0.432$).
  \item \textbf{Simultaneous dominance of WM-MPPI on core window, inner core margin, and thermal gradient:} WM-MPPI is the only controller achieving highly significant improvements across all core quality metrics simultaneously---raising wide-window occupancy to $0.787 \pm 0.088$ ($+13.8$, $+6.9$, and $+9.2$ percentage points over Gas-PID, SS-PID, and LQ-MPC; all per-metric $p_{\mathrm{holm}} = 0.0059$, $d_z \in [1.43, 2.25]$), raising the inner core-margin belly fraction to $0.613 \pm 0.096$ ($+13.8$, $+6.0$, and $+8.4$ percentage points; all $p_{\mathrm{holm}} = 0.0059$, $d_z \in [1.60, 2.13]$), cutting under-firing steps to $42.6 \pm 17.7$ with maximum consecutive run $\le 3$ steps (zero over-firing across all 40 runs), and suppressing $\mathrm{gap44}$ to $0.51 \pm 1.07\,\mathrm{K\cdot min}$ (zero on 6/10 seeds; $98.0\%$--$99.5\%$ reduction; all $p_{\mathrm{holm}} = 0.0059$, $|d_z| > 6.3$). Even under a stricter joint $m = 6$ Holm family spanning both $\mathrm{tc\_win\_frac}$ and $\mathrm{gap44}$, all six comparisons remain significant ($p_{\mathrm{holm}} \le 0.0117$). Soft-sensor diagnostics across the 10 WM-MPPI runs corroborate the slow-component mechanism observed in Section~\ref{sec:p2}: discrete-slab sawtooth fluctuations account for $95.3\%$--$99.5\%$ (mean $98.0\%$) of raw $tc_{\star}$ variance, yielding near-zero raw correlation ($r \in [-0.086, +0.210]$, mean $+0.057$), whereas against the 15-step smoothed slow component ($\mathrm{std} = 0.27$--$0.86\,\mathrm{K}$ vs.\ $\mathrm{std}(\hat{t}_c) = 0.49$--$0.92\,\mathrm{K}$) the Eulerian soft sensor achieves $r_{\mathrm{slow}} \in [+0.270, +0.855]$ (mean $+0.614$) with mean level bias $+0.06$ to $+0.60\,\mathrm{K}$, and tracks smoothed thermal-gradient trends ($r_{\mathrm{gap,sm}} \in [+0.445, +0.887]$) alongside a systematic $+15.39$ to $+15.78\,\mathrm{K}$ positive offset. Notably, as Section~\ref{sec:h2} shows, the near-zero $\mathrm{gap44}$ relies in part on this uncalibrated conservative gradient bias.
  \item \textbf{Smooth actuation, zero gas violations, and energy nuance:} WM-MPPI reduces $du$ to $0.0186$, a $73.3\%$ reduction relative to both PID controllers ($p_{\mathrm{holm}} = 0.0059$) and well below the $0.207$ limit. All four arms achieve $0.00\,\mathrm{min}$ firing and preheating gas violations across all 10 seeds. For energy $E$, Holm-adjusted Wilcoxon tests detect no statistically significant difference between WM-MPPI and any baseline ($p_{\mathrm{holm}} = 0.1934$); however, because the paired bootstrap 95\% CIs exclude zero with small point shifts ($+0.0035$ vs.\ Gas-PID, $+0.0033$ vs.\ SS-PID, and $-0.0050$ vs.\ LQ-MPC, all $<0.4\%$ of mean energy), we report ``no detected significant difference'' rather than claiming statistical equivalence. As shown in Fig.~\ref{fig:n10}d, all four arms share the exact same 8/10 hard-constraint pass rate, failing solely on seeds 3004 and 3008 (e.g., on seed 3004, $E = 1.4992$ for WM-MPPI vs.\ $1.5058$ for LQ-MPC), confirming at the distributional level that the shared energy breach observed on seed 2203 stems from extreme low-calorific fuel drift $\eta(t)$ rather than a controller defect.
\end{enumerate}

\subsection{Soft-Sensor Gradient Bias Calibration Study}
\label{sec:h2}

Keeping all weights fixed, this same-stack calibration experiment introduces a constant level offset $c$ in the gradient penalty term by replacing $\hat{g}_\ell$ with $\hat{g}_\ell - c$: uncalibrated S0 uses $c = 0\,\mathrm{K}$, whereas calibrated S1 uses $c = 15.4\,\mathrm{K}$ (estimated offline). Evaluated on seeds 2901--2903 with WM-MPPI ($w_{\mathrm{pre,max}} = 0.5$) as the primary subject and LQ-MPC as an auxiliary reference, all 12 runs are listed in Table~\ref{tab:h2}.

\begin{table}[!htbp]
\centering
\caption{Same-stack soft-sensor gradient bias calibration comparison (seeds 2901--2903, \texttt{EVAL} 500--699)}
\label{tab:h2}
\small
\setlength{\tabcolsep}{4pt}
\resizebox{\textwidth}{!}{%
\begin{tabular}{@{}llcccccccc@{}}
\toprule
\textbf{Arm} & \textbf{Seed} & $\mathrm{gap44}$ & \textbf{Win} & $\overline{tc}_{\star}$ (K) & \textbf{Max under} & $\mathrm{gas\_f}$ (min) & $\mathrm{gas\_p}$ (min) & $E$ & \textbf{Hard} \\
\midrule
WM-MPPI\_S0 & 2901 & 0.000 & 0.710 & 1241.27 & 3 & 0.00 & 0.00 & 1.4750 & 4/4 \\
WM-MPPI\_S1 & 2901 & 67.699 & 1.000 & 1251.10 & 0 & 1.50 & 0.00 & 1.4770 & Violation \\
WM-MPPI\_S0 & 2902 & 0.069 & 0.780 & 1242.21 & 2 & 0.00 & 0.00 & 1.3923 & 4/4 \\
WM-MPPI\_S1 & 2902 & 84.660 & 1.000 & 1252.07 & 0 & 18.50 & 0.00 & 1.3912 & Violation \\
WM-MPPI\_S0 & 2903 & 0.026 & 0.750 & 1241.92 & 2 & 0.00 & 0.00 & 1.4165 & 4/4 \\
WM-MPPI\_S1 & 2903 & 79.997 & 1.000 & 1251.84 & 0 & 15.50 & 0.00 & 1.4168 & Violation \\
\midrule
LQ-MPC\_S0 & 2901 & 23.767 & 0.635 & 1240.08 & 3 & 0.00 & 0.00 & 1.4921 & Violation$^{*}$ \\
LQ-MPC\_S1 & 2901 & 57.760 & 0.740 & 1241.88 & 2 & 0.00 & 0.00 & 1.4926 & Violation$^{*}$ \\
LQ-MPC\_S0 & 2902 & 30.654 & 0.690 & 1240.95 & 3 & 0.00 & 0.00 & 1.3886 & 4/4 \\
LQ-MPC\_S1 & 2902 & 65.027 & 0.785 & 1242.75 & 2 & 0.00 & 0.00 & 1.3890 & 4/4 \\
LQ-MPC\_S0 & 2903 & 28.574 & 0.685 & 1240.70 & 3 & 0.00 & 0.00 & 1.4155 & 4/4 \\
LQ-MPC\_S1 & 2903 & 63.081 & 0.755 & 1242.50 & 2 & 0.00 & 0.00 & 1.4160 & 4/4 \\
\bottomrule
\end{tabular}}

\vspace{0.3em}
\parbox{\textwidth}{\raggedright\footnotesize $^{*}$ On seed 2901, LQ-MPC exceeds the energy cap on both S0 and S1 ($E = 1.4921/1.4926 > 1.4795$) due to seed-specific fuel drift, unrelated to gradient bias calibration.}
\end{table}

\noindent\textbf{Pre-registered outcome: 0/3 seeds pass for WM-MPPI (``Not Supported'').} Although all three seeds satisfy the occupancy gain threshold ($\Delta\mathrm{win} \ge +0.10$, observed $+0.290$ / $+0.220$ / $+0.250$), all three simultaneously fail the hard-constraint gate and the gradient gate ($\mathrm{gap44}(\mathrm{S1}) \le 1.0\,\mathrm{K\cdot min}$).

Despite failing the strict deployment gate, this calibration experiment uncovers important process physics:
\begin{enumerate}
  \item \textbf{Confirmation of systematic soft-sensor bias:} Under closed-loop S1, the calibrated residual $\overline{\hat{g} - c - \mathrm{gap}_{\star}}$ is only $+0.84$ / $+0.96$ / $+1.05\,\mathrm{K}$, confirming a systematic $+15.4\,\mathrm{K}$ positive bias in the mismatched Eulerian gradient estimate.
  \item \textbf{Implicit safety cushion and multi-objective physical trade-off:} Removing this bias elevates WM-MPPI\_S1 core-window occupancy to $1.000$ on all three seeds (lifting mean $tc_{\star}$ by $\approx 9.8\,\mathrm{K}$ from $1241.27$--$1242.21\,\mathrm{K}$ to $1251.10$--$1252.07\,\mathrm{K}$, near the window center $1252.94\,\mathrm{K}$, with zero under-firing). However, $\mathrm{gap44}$ surges from $\approx 0$ to $67.70$ / $84.66$ / $80.00\,\mathrm{K\cdot min}$, and firing-zone gas excursions $\mathrm{gas\_f}$ rise to $1.50$ / $18.50$ / $15.50\,\mathrm{min}$ (while energy and preheating limits remain satisfied). Thus, the uncalibrated positive bias in S0 inadvertently acted as a conservative safety cushion; under the current cost weights and gas limits, single-parameter bias removal cannot safely lift core temperature to the window center without tripping firing-zone gas and gradient trade-offs.
  \item \textbf{Consistency on auxiliary LQ-MPC:} LQ-MPC shows the same directional shift ($\Delta\mathrm{win}$ $+0.105$ / $+0.095$ / $+0.070$, $\Delta\mathrm{gap44}$ $+33.99$ / $+34.37$ / $+34.51\,\mathrm{K\cdot min}$) at smaller magnitude, corroborating the generality of this physical trade-off.
\end{enumerate}

\FloatBarrier
\subsection{Single-Step Inference Latency and Real-Time Feasibility}
\label{sec:latency}

\begin{figure}[!htbp]
  \centering
  \includegraphics[width=\textwidth]{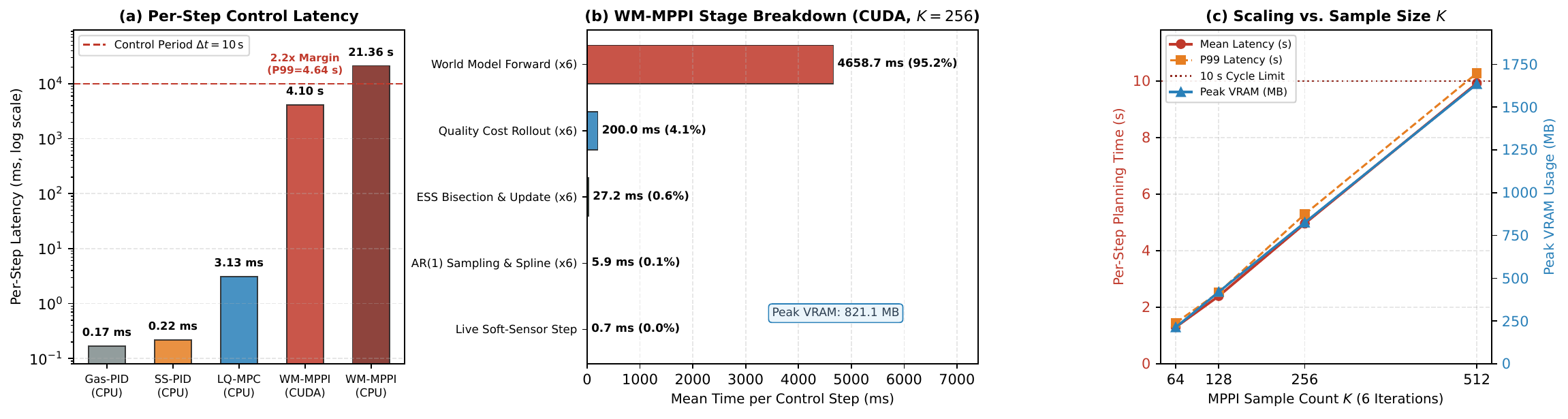}
  \caption{Per-step inference and planning latency profiling (RTX 3050 Ti 4\,GB, FP32). (a)~Log-scale per-step latency across controllers against the $10\,\mathrm{s}$ control period limit; (b)~five-stage breakdown of WM-MPPI ($K = 256$, 6 iterations); (c)~linear scaling of latency and peak VRAM across $K \in \{64, 128, 256, 512\}$.}
  \label{fig:latency}
\end{figure}

To verify real-time feasibility within the industrial $\Delta t = 10\,\mathrm{s}$ control period, we benchmark computational latency on a consumer laptop GPU (NVIDIA GeForce RTX 3050 Ti Laptop GPU, 4\,GB VRAM, PyTorch 2.5.1+cu121, FP32) across three profiles: (1)~end-to-end single-step control latency across all four controllers; (2)~five-stage breakdown and peak VRAM profiling of WM-MPPI (CUDA, $K = 256$, $n_{\mathrm{iter}} = 6$); and (3)~latency and memory scaling over sample sizes $K \in \{64, 128, 256, 512\}$, with strict \texttt{torch.cuda.synchronize()} timing. Results are summarized in Table~\ref{tab:latency} and Fig.~\ref{fig:latency}.

\begin{table}[!htbp]
\centering
\caption{Per-step control latency and real-time margin across controllers ($\Delta t = 10\,\mathrm{s}$, RTX 3050 Ti 4\,GB, FP32)}
\label{tab:latency}
\small
\resizebox{\textwidth}{!}{%
\begin{tabular}{@{}lccccccc@{}}
\toprule
\textbf{Controller \& Device} & \textbf{Mean (ms)} & \textbf{Std (ms)} & \textbf{P50 (ms)} & \textbf{P95 (ms)} & \textbf{P99 (ms)} & \textbf{Cycle Load} & \textbf{Margin (P99)} \\
\midrule
Gas-PID (CPU) & 0.17 & 0.02 & 0.16 & 0.21 & 0.22 & 0.002\% & $>4\times 10^4\times$ \\
SS-PID (CPU)  & 0.22 & 0.02 & 0.21 & 0.26 & 0.29 & 0.002\% & $>3\times 10^4\times$ \\
LQ-MPC (CPU)  & 3.13 & 2.68 & 2.32 & 6.76 & 12.38 & 0.031\% & $807.7\times$ \\
\textbf{WM-MPPI $K=256$ (CUDA)} & \textbf{4095.73} & \textbf{237.59} & \textbf{3992.09} & \textbf{4535.75} & \textbf{4643.09} & \textbf{40.96\%} & \textbf{2.2$\times$} \\
WM-MPPI $K=256$ (CPU)  & 21359.98 & 559.67 & 21463.45 & 21902.68 & 21915.14 & 213.60\% & 0.5$\times$ (overrun) \\
\bottomrule
\end{tabular}}
\end{table}

Three quantitative findings emerge: (1)~on a 4\,GB consumer GPU in FP32, WM-MPPI ($K = 256$) achieves an end-to-end mean latency (with step-boundary synchronization only) of $4.10\,\mathrm{s}$ and P99 latency of $4.64\,\mathrm{s}$ ($41.0\%$ cycle load, $2.2\times$ margin) in Benchmark~A, whereas CPU-only execution takes $21.36\,\mathrm{s}$ and overruns the $10\,\mathrm{s}$ cycle, confirming the necessity of batched GPU inference; (2)~under fine-grained five-stage profiling (Benchmark~B, which inserts explicit \texttt{torch.cuda.synchronize()} barriers after every sub-stage), total per-step latency rises to a mean of $4.89\,\mathrm{s}$ and P99 of $5.85\,\mathrm{s}$ ($1.7\times$ conservative real-time margin), and in the $K$-scaling sweep (Benchmark~C) $K = 256$ measures $4.96\,\mathrm{s}$ mean / $5.29\,\mathrm{s}$ P99 ($1.9\times$ margin). This $+0.8\,\mathrm{s}$ shift relative to Benchmark~A reflects per-stage synchronization overhead, possibly aggravated by sustained GPU load (GPU temperature and clock frequencies were not instrumented); across all three measurement protocols, WM-MPPI maintains a $1.7\times$--$2.2\times$ P99 real-time margin. Within Benchmark~B, \textbf{batched world-model forward inference accounts for 95.2\% of single-step compute} ($4658.7\,\mathrm{ms}$), while quality cost and soft-sensor rollouts take only 4.1\% ($200.0\,\mathrm{ms}$), ESS bisection 0.6\%, AR(1) sampling 0.1\%, and live soft-sensor update $<0.1\%$, with peak VRAM of just $821.1\,\mathrm{MB}$; and (3)~across $K \in \{64, 128, 256, 512\}$, both mean latency ($1.30 \to 2.40 \to 4.96 \to 9.92\,\mathrm{s}$) and peak VRAM ($213.9 \to 420.5 \to 825.7 \to 1634.7\,\mathrm{MB}$) scale nearly linearly, indicating that $K = 256$ is an appropriate FP32 operating point and that FP16/BF16 or TensorRT deployment directly targets 95\% of the compute bottleneck.

\subsection{Result Boundaries and Limitations}
\label{sec:bounds}

While Section~\ref{sec:n10} establishes $n = 10$ statistical significance against Gas-PID, SS-PID, and LQ-MPC and Section~\ref{sec:latency} confirms real-time feasibility on a consumer GPU, five study boundaries remain: (1)~the exploratory preheating weight, joint comparison, and gradient bias calibration studies are $n = 3$ analyses where joint gates failed and bias calibration was not supported, and do not constitute plant qualification; (2)~all four arms exceed the research energy threshold on extreme low-calorific seeds (3004 and 3008), and roller speed was held fixed ($dv \equiv 0$) throughout, leaving burner--speed co-optimization unexplored; (3)~although the Eulerian soft sensor tracks the 15-step smoothed slow core-temperature component ($r_{\mathrm{slow}} \in [0.270, 0.855]$, mean $0.614$ across $n = 10$), raw step-wise correlation remains near zero because $95.3\%$--$99.5\%$ of raw $tc_{\star}$ variance stems from unobservable discrete-slab transport sawtooth, and no sensing-improvement claim is made; (4)~component-level ablations of the world model and MPPI (e.g., $B_{\mathrm{phys}}$, leaky kernel, counterfactual loss, and ESS bisection) remain to be systematically quantified; and (5)~the firing window $[1237.94,\, 1267.94]\,\mathrm{K}$ and hard limits are research settings rather than factory specifications, and all results stem from a lumped-parameter reduced-order physics twin (with merged gas--lining capacity, uniform flue-gas flow, neighbor-truncated radiation, and wrapped endpoint indexing) without real-kiln validation, so the controller is not directly plant-deployable.

\FloatBarrier
\section{Conclusion and Future Work}
\label{sec:conclusion}

We presented a physics-aware spatio-temporal world model and grouped MPPI control framework oriented toward product firing quality in a 20-zone industrial roller kiln physics twin. The lightweight world model (617{,}417 parameters) integrates physical transport attention biases and a three-head continuous-time leaky-kernel ensemble (providing uncalibrated dispersion for OOD risk penalization) to forecast 800\,s multi-zone gas dynamics with strictly monotonic action responses (terminal RMSE $= 5.22\,\mathrm{K}$). Coupled with a deliberately mismatched two-node Eulerian soft sensor and a 28-dimensional grouped spline MPPI planner optimizing a process-aligned quality cost, the closed-loop system achieves clear empirical gains and well-defined boundaries: (1)~in a fresh $n = 10$ CRN-paired four-arm benchmark, WM-MPPI raises core-window occupancy to $0.787 \pm 0.088$ ($+13.8$, $+6.9$, and $+9.2$ percentage points over Gas-PID, SS-PID, and LQ-MPC) and inner core-margin occupancy to $0.613 \pm 0.096$ with zero over-firing, while slashing the thermal-gradient exceedance integral $\mathrm{gap44}$ to $0.51 \pm 1.07\,\mathrm{K\cdot min}$ ($98.0\%$--$99.5\%$ reduction, aided in part by the uncalibrated soft sensor's conservative gradient bias), achieving $p_{\mathrm{holm}} = 0.0059$ per metric ($m = 3$; joint $m = 6$, $p_{\mathrm{holm}} \le 0.0117$) with $0.00\,\mathrm{min}$ gas violations, no detected statistically significant energy difference ($p_{\mathrm{holm}} = 0.1934$, point shifts $<0.4\%$), and an 8/10 hard-constraint pass rate shared identically across all four arms due to two extreme fuel-drift seeds; (2)~on a 4\,GB consumer GPU (FP32), WM-MPPI ($K = 256$) achieves a P99 latency of $4.64\,\mathrm{s}$ end-to-end ($2.2\times$ margin) and $5.29$--$5.85\,\mathrm{s}$ under synchronized stage-wise profiling ($1.7\times$--$1.9\times$ conservative margin for $\Delta t = 10\,\mathrm{s}$, $821.1\,\mathrm{MB}$ peak VRAM), with 95.2\% of runtime concentrated in batched world-model inference; and (3)~preheating weight and gradient bias calibration studies expose narrow preheating margins and a fundamental physical trade-off among core-window occupancy, thermal gradient, and firing-zone gas limits.

Future work will focus on: (1)~conducting systematic component-level ablations and unlocking joint burner--roller-speed optimization to expand feasibility under extreme fuel-drift disturbances; (2)~incorporating online adaptive soft-sensor calibration and explicit safety filters to better navigate the multi-objective physical trade-off, while migrating world-model inference to FP16/TensorRT to further increase real-time margin; and (3)~performing offline identification and closed-loop validation on a real industrial roller kiln to verify sim-to-real transferability.

\FloatBarrier
\bibliographystyle{unsrtnat}
\bibliography{roller_kiln_world_model_en_references}

\end{document}